\pdfoutput=1
\documentclass[10pt,twocolumn]{article}

\usepackage[letterpaper,margin=0.70in,columnsep=0.22in]{geometry}
\usepackage[utf8]{inputenc}
\usepackage[T1]{fontenc}
\usepackage{lmodern}
\usepackage{amsmath,amssymb}
\usepackage{graphicx}
\usepackage{xcolor}
\usepackage{longtable}
\usepackage[numbers,sort&compress]{natbib}
\usepackage{hyperref}

\newcommand{\toprule}{\hline\noalign{\smallskip}}
\newcommand{\midrule}{\noalign{\smallskip}\hline\noalign{\smallskip}}
\newcommand{\bottomrule}{\noalign{\smallskip}\hline}

\hypersetup{
  colorlinks=true,
  linkcolor=blue!55!black,
  citecolor=blue!55!black,
  urlcolor=blue!55!black,
  pdftitle={Learning Substructural Logic and Formal Contracts from Zero-Code Priors: A Controlled Study Across Python, Rust, Stim, and Rattle},
  pdfauthor={Kunjian Wang}
}

\title{\bfseries Learning Substructural Logic and Formal Contracts\\from Zero-Code Priors: A Controlled Study Across\\Python, Rust, Stim, and Rattle}

\author{
  Kunjian Wang\thanks{\texttt{ai.conditioner0@gmail.com}} \\
  Beijing Computational Science Research Center
}

\date{}

\begin{document}
\maketitle

\begin{abstract}
Whether transformer language models genuinely acquire substructural invariants---unrestricted structural use, affine use-at-most-once ownership, linear use-exactly-once quantum resource conservation, and formally proved contracts---is typically confounded by uneven pretraining exposure, mismatched decode budgets, and non-isomorphic syntax. We compile canonical stabilizer directed acyclic graphs (\texttt{ResourceFlowDAG}) one-to-one into \textbf{Structural Python}, \textbf{Affine Move-Only Rust} (\texttt{edition 2024}), and \textbf{Linear Stim QEC} (evaluated strictly under the classical Stim stabilizer simulator rather than physical quantum hardware), paired with four-way formal verifiers and counterfactual anti-shortcut suites across zero-code, math-only, and code-pretrained $1\mathrm{B}$ \texttt{DataDecide} models on TPU~v5e. First, under fixed $512/1{,}024$-token caps, a $3.9\times$ substructural verbosity tax truncates $1{,}500/1{,}500$ failed Rust rollouts while scoring $100\%$ ($7/7$) on budget-fitting items; on unconfounded OOD-Scale Stim circuits ($100\% \le 1{,}024$ tokens), substructural Resource Violation Rate (RVR $= 61.7\%$, or $90.2\%$ of failures) dominates, mirroring Python's $58.3\%$ semantic error rate. Classical code pretraining (\texttt{dolma1\_7}) yields positive early OOD-Scale transfer ($35.0\%$ vs.\ $15.0\%$ at $3\mathrm{M}$ tokens, $p=0.00183$), while $10$-iteration Group Relative Policy Optimization (GRPO) suppresses Stim OOD-Scale RVR by up to $18.3\,\mathrm{pp}$ ($61.7\% \to 43.3\%$) and Regime-Shift RVR by $10.0\,\mathrm{pp}$ ($26.7\% \to 16.7\%$). Second, to remove cross-language syntax confounds and test unconfounded Rust, we compile the same DAGs into Anthropic's open-source \textbf{Rattle} compiler and \textbf{AnTT} proof assistant across a same-syntax ladder---\textbf{Rattle-Affine}, \textbf{Rattle-Linear} (no-\texttt{Drop}), and \textbf{Rattle-Contract} (AnTT-proved \texttt{requires}/\texttt{ensures})---alongside unconfounded Rust ($1{,}536/2{,}048$-token caps). Lifting the $512$-token ceiling drives Rust ID Pass@1 from $9.0\%$ to $100\%$ by $6\mathrm{M}$ tokens. Under identical Rattle syntax at $1.0\mathrm{M}$ tokens, \textbf{Rattle-Contract} reaches $68.0\%$ ID Pass@1 ($0.0\%$ syntax errors, lowest $0.00209$ val loss), significantly outperforming Rattle-Affine ($45.0\%$, $p=0.00019$) and Rattle-Linear ($56.0\%$, $p=0.029$). All four branches saturate ID at $100\%$ (including $100/100$ AnTT-proved programs) by $6\mathrm{M}$--$8\mathrm{M}$ tokens, and OOD-Scale semantic errors fall monotonically from $20.0\%$ (Rust) to $15.0\%$ (Affine), $13.3\%$ (Linear), and $8.3\%$ (Contract). Yet Rattle-Affine achieves higher OOD Pass@1 ($8.3\%$ vs.\ $3.3\%$) with lower OOD val loss ($0.204$ vs.\ $0.296$), and every SFT and GRPO model collapses to $0.0\%$ under physical-ID permutation (\texttt{OOD-Permute-60}).
\end{abstract}

\section{Introduction}
Software verification and quantum circuit synthesis both hinge on enforcing resource discipline across sequential state transitions. In type theory, substructural logics govern variable duplication (\emph{contraction}) and disposal (\emph{weakening}) \citep{girard1987linear,walker2005substructural}. Standard imperative languages like Python permit arbitrary aliasing and discarding (\emph{structural}); Rust enforces move-only ownership and exclusive mutable borrowing at compile time (\emph{affine}, forbidding contraction while allowing drop) \citep{jung2018rustbelt}; and Clifford circuits forbid both cloning and implicit discarding of entangled ancillas before measurement/reset (\emph{linear}) \citep{gidney2021stim}.

Although transformer language models generate plausible programs at scale, bounded-depth attention and recurrent approximations face theoretical limits on sequential state tracking \citep{merrill2023parallelism,merrill2024illusion} and often rely on positional shortcuts rather than true state automata \citep{liu2023shortcuts}. Moreover, cross-language evaluations are routinely confounded by pretraining code exposure \citep{soldaini2024dolma,aryabumi2024tocode} and mismatched problem difficulty.

To isolate how $1\mathrm{B}$ sequence models learn substructural invariants from scratch and respond to formal verifiers, we compile isomorphic stabilizer graphs into Structural Python, Affine Rust, and Linear Stim, training controlled \texttt{DataDecide} checkpoints \citep{magnusson2025datadecide,groeneveld2024olmo} on TPU~v5e. We test three pre-registered hypotheses:
\begin{itemize}
    \item \textbf{H1 (Substructural State-Tracking Bottleneck):} When learned from a zero-code $1\mathrm{B}$ base over semantically isomorphic graphs, does learnability and OOD extrapolation degrade monotonically as $\text{Structural} \ge \text{Affine} > \text{Linear}$, with Resource Violation Rate (RVR) dominating OOD failures?
    \item \textbf{H2 (Pretraining Prior Decoupling):} Comparing \texttt{no-math-code}, \texttt{no-code}, and \texttt{dolma1\_7} pretraining recipes, does unconstrained classical code prior help or interfere with affine ownership and linear quantum synthesis?
    \item \textbf{H3 (Verifier Information Efficiency \& RLVR):} Do structured compiler diagnostics outperform binary \texttt{FAIL} feedback in multi-turn repair \citep{chen2024selfdebug,olausson2024selfrepair}, and does outcome- or span-weighted GRPO \citep{shao2024deepseekmath,deepseekai2025r1} suppress OOD substructural violations?
\end{itemize}

Across $125$ cross-language checkpoints (plus $52$ same-syntax Rattle and unconfounded Rust checkpoints), two-seed controls, linear probes, and counterfactual diagnostics, we establish five refined findings: (1) \textbf{a substructural verbosity tax} reverses naive ID rankings ($\text{Stim } 100\% > \text{Python } 79.0\% > \text{Rust } 9.0\%$) via token-budget truncation, while unconfounded Stim OOD-Scale confirms H1's RVR bottleneck ($61.7\%$ RVR) alongside cross-paradigm error redistribution into Python semantic failures ($58.3\%$); (2) \textbf{positive code-prior transfer} under H2 ($p=0.00183$ at $3\mathrm{M}$); (3) \textbf{saturation/truncation dead-zones} for Repair-SFT versus \textbf{GRPO RVR suppression} ($-15.0$ to $-18.3\,\mathrm{pp}$ OOD-Scale, $-10.0\,\mathrm{pp}$ Regime-Shift); (4) \textbf{representation--generation dissociation} ($81.7\%$ Rust probe F1 vs.\ $9.0\%$ Pass@1) paired with $55.0\%$--$100\%$ permutation shortcut gaps; and (5) \textbf{controlled same-syntax substructural scaling in Rattle + AnTT} \citep{anthropic2026rattle}, where lifting the decode cap to $1{,}536/2{,}048$ drives Rust ID Pass@1 to $100\%$, \textbf{Rattle-Contract} accelerates $1.0\mathrm{M}$ sample efficiency ($68.0\%$ vs.\ $45.0\%$ Affine, $p=0.00019$; $56.0\%$ Linear, $p=0.029$) and lowers $8\mathrm{M}$ OOD semantic errors monotonically ($20.0\% \to 8.3\%$), yet all Rattle SFT and GRPO checkpoints collapse to $0.0\%$ on \texttt{OOD-Permute-60}.

\section{Related Work}
\paragraph{Quantum Circuit Synthesis \& Verifiable RL.}
Recent benchmarks evaluate LLM quantum code generation using Qiskit or OpenQASM-3 compilation and statevector checks, including \texttt{QCircuitBench} \citep{yang2024qcircuitbench}, \texttt{QASM-Eval} \citep{fu2026qasmeval}, and GRPO with quantum verifiable rewards on Qiskit-HumanEval \citep{dupuis2025quantumvr}. Unlike prior studies that fine-tune code-pretrained assistants on heterogeneous quantum libraries, our work intervenes causally using zero-code \texttt{DataDecide} base models and embeds linear quantum constraints inside a $100\%$ semantically isomorphic framework alongside Python and Rust.

\paragraph{Multilingual Code Repair \& Affine Rust Ownership.}
Execution-based multilingual suites such as \texttt{xCodeEval} \citep{khan2024xcodeeval} and \texttt{Multi-SWE-bench} \citep{zan2025multiswebench} highlight cross-language repair disparities, while specialized C-to-Rust translation systems---including \texttt{PtrTrans} \citep{yuan2025ptrtrans}, \texttt{PR2} \citep{gao2026pr2}, and the \texttt{TRACTOR} benchmark \citep{okhravi2026tractor}---identify borrow-checker conflicts (\texttt{E0382}/\texttt{E0597}) and verbose ownership scaffolding as central LLM bottlenecks. Most recently, Anthropic released \textbf{Rattle} \citep{anthropic2026rattle}, a Rust-inspired research-preview language pairing linear-by-default ownership with \textbf{AnTT}, a parallelized cubical proof assistant verifying \texttt{requires}/\texttt{ensures} contracts at compile time. Our controlled setting both isolates Rust's affine verbosity tax directly from task semantics and provides an early controlled benchmark comparing affine, linear, and AnTT-contract verification inside a single identical syntax.

\section{Semantically Isomorphic Benchmark}
\label{sec:benchmark}

\subsection{ResourceFlowDAG \& 1-to-1 Compilers}
Each Track~1 instance starts from $\mathcal{G} = \texttt{ResourceFlowDAG}(W, D, K_{\text{anc}}, s)$ over $W$ data wires and $K_{\text{anc}}$ ancillas with seed $s$. Sampling places an initial $\{\texttt{H}, \texttt{S}\}$ layer on $0\dots W{-}1$, $D$ disjoint-wire Clifford layers ($\texttt{CX}$/$\texttt{CZ}$ with $p=0.72$, remainder $\{\texttt{H},\texttt{S}\}$), and $K_{\text{anc}}$ lowest-weight canonical stabilizer syndrome checks simulated classically via \texttt{Stim} \citep{gidney2021stim} (all quantum evaluations run strictly under the classical Stim stabilizer simulator, with no physical quantum hardware). Three deterministic compilers emit trace-identical code:
\begin{itemize}
    \item \textbf{Structural Python:} Emits \texttt{def build\_circuit(ctx):} calling \texttt{ctx.\{h,s,cx,cz,tick,mr,detector,observable\}} over copyable integer wire indices.
    \item \textbf{Affine Rust (\texttt{edition 2024}):} Links \texttt{qlib.rs}, defining non-\texttt{Copy}, non-\texttt{Clone} \texttt{pub struct Qubit(usize)} and \texttt{MeasId(usize)}. Every gate moves ownership by value and rebinds handles (e.g., \texttt{(q0, q1) = ctx.cx(q0, q1);}), triggering compile-time \texttt{E0382} errors on aliasing or post-move reuse.
    \item \textbf{Linear Stim QEC:} Emits flat Stim instructions separated by \texttt{TICK}, ending with \texttt{MR}, \texttt{DETECTOR rec[-k]}, and \texttt{OBSERVABLE\_INCLUDE(0)}.
\end{itemize}

\subsection{Zero-Leakage SHA-256 Splits}
Each DAG computes a SHA-256 topology hash over canonicalized \texttt{init}, \texttt{layers}, and \texttt{syndrome\_checks}. Disjoint pools are sampled held-out-first: $150$ \texttt{id\_test}, $100$ \texttt{ood\_scale}, $2{,}000$ \texttt{on\_policy}, and $24{,}000$ \texttt{train} DAGs. To fit all stages within the $12\mathrm{h}$ single-worker TPU envelope, evaluation runs on fixed subsets of $100$ \texttt{id\_test} ($W\in[3,6], D\in[3,8], K_{\text{anc}}\in[1,3]$) and $60$ \texttt{ood\_scale} ($W\in[7,10], D\in[9,14], K_{\text{anc}}\in[3,5]$) tasks.

\subsection{Four-Way Formal Verifiers}
Extracted completions receive one of four mutually exclusive labels: (1) \texttt{PASS}, valid and trace-equivalent under noiseless Stim tableau simulation across \texttt{BASE}, $X_i$, and phase-sensitive $Z_i$ probes plus exact detector/observable parities; (2) \texttt{ERR\_SYNTAX}, parser/compiler failure including incomplete-generation unclosed delimiters; (3) \texttt{ERR\_SUBSTRUCTURAL} (\textbf{RVR}), matching \texttt{rustc --emit=metadata --error-format=json} codes \texttt{\{E0382, E0499, E0502, E0505, E0506, E0507, E0597\}} (plus \texttt{MISSING\_BORROW\_PEEK}) in Rust, or static \texttt{NO\_CLONING\_ALIAS}, \texttt{ANCILLA\_LEAK}, \texttt{ANCILLA\_UNRESET\_LEAK}, and non-deterministic \texttt{detector\_error\_model()} checks (\texttt{NON\_DET\_DETECTOR}) in Stim; and (4) \texttt{ERR\_SEMANTIC}, structurally valid code whose syndromes or Pauli tableau diverge.

\subsection{Anti-Shortcut \& Track~2 Transfer Suites}
Stage~E evaluates two $n=60$ disjoint counterfactual suites: \textbf{\texttt{OOD-Permute-60}} ($W\in[4,7], D\in[4,9], K_{\text{anc}}\in[2,3]$) remaps wires to non-contiguous indices in $\{0,\dots,15\}$ and randomizes identifiers (Rust via \texttt{CircuitCtx::new\_mapped}), measuring $\text{Gap} = (\text{ID P@1} - \text{Perm P@1}) / \text{ID P@1}$; \textbf{\texttt{OOD-Regime-Shift-60}} ($W\in[3,6], D\in[3,7]$) toggles \texttt{borrow\_peek(\&q0)} on odd Rust items and forces serial reuse of a single ancilla with mandatory intermediate \texttt{MR} across $3$--$4$ Stim rounds. Track~2 ($n=40$) tests zero-shot transfer to few-shot $d=5$ QEC families (repetition, rotated surface X/Z, Steane $[[7,1,3]]$) and standalone Rust/Python ownership tasks.

\section{Experimental Setup}

\begin{figure*}[t]
    \centering
    \includegraphics[width=\textwidth]{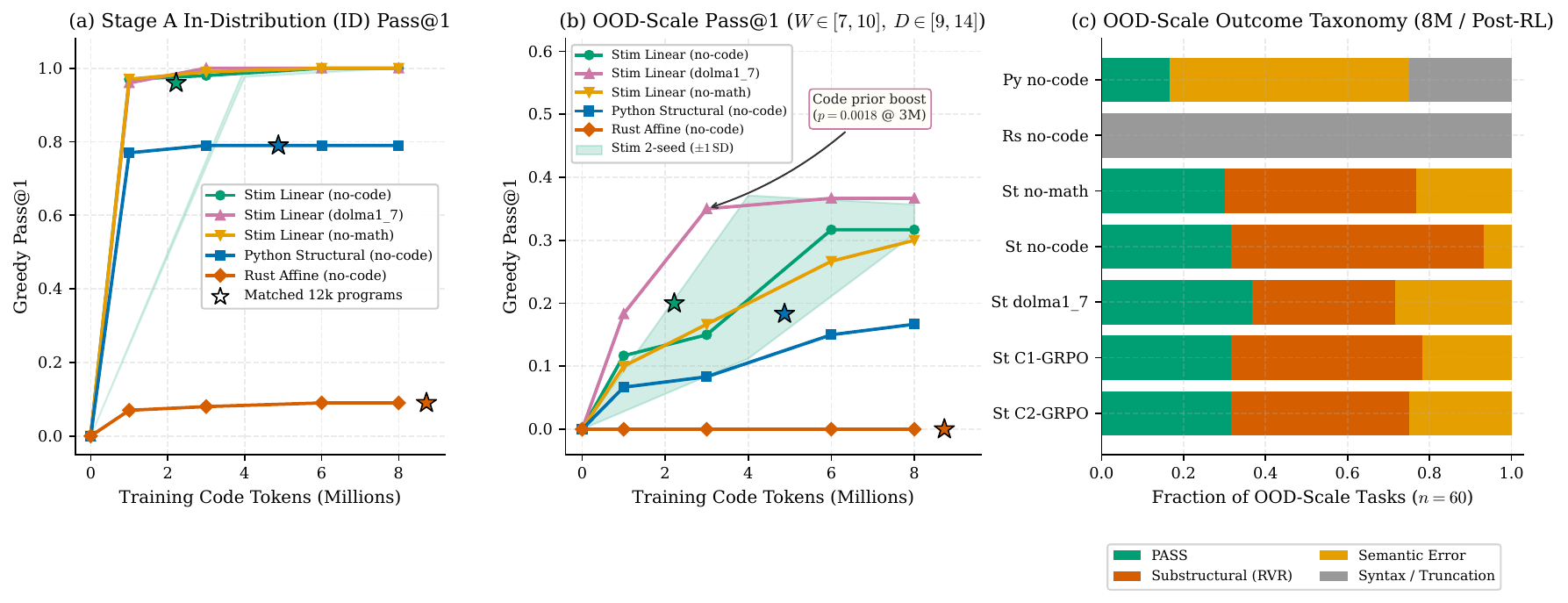}
    \caption{\textbf{Stage A Scaling and OOD-Scale Failure Decomposition.} (a) In-distribution Pass@1 across $0$--$8\mathrm{M}$ code tokens; stars mark the $12{,}000$-program checkpoint (Stim $2.22\mathrm{M}$, Python $4.87\mathrm{M}$, Rust $8.72\mathrm{M}$). (b) OOD-Scale Pass@1 ($W\in[7,10], D\in[9,14]$) with two-seed sample $\pm 1\,\mathrm{SD}$ shading; \texttt{dolma1\_7} accelerates early OOD generalization ($p=0.00183$ at $3\mathrm{M}$). (c) OOD-Scale outcome breakdown ($n=60$): Stim fails primarily via RVR ($61.7\%$), which GRPO reduces to $43.3\%$.}
    \label{fig:stage_a}
\end{figure*}

\paragraph{Pretrained $1\mathrm{B}$ Baselines.}
We initialize from three \texttt{DataDecide-dolma1\_7-1B} checkpoints at step $69{,}369$ ($16$ layers, $d_{\text{model}}=2048$, $16$ heads, $\text{vocab}=50{,}280$, RoPE $\theta=10{,}000$, RMSNorm, SwiGLU, \texttt{seq\_len=2048}) \citep{magnusson2025datadecide,groeneveld2024olmo}: \texttt{no-math-code}, \texttt{no-code}, and \texttt{dolma1\_7} (seed \texttt{step69369-seed-default}; multi-seed uses \texttt{step69369-seed-large-aux-2}).

\paragraph{Stage A: Packed Continued Pretraining.}
Each branch trains independently on one language for $8{,}000{,}000$ code tokens, packing \texttt{<|spec|>...<|code|>...<|eos|>} with completion-only loss masking, $5\%$ FineWeb-Edu replay \citep{penedo2024fineweb}, document-masked causal attention, AdamW ($\beta_1=0.9, \beta_2=0.95, \text{wd}=0.1, \text{clip}=1.0$, \texttt{bfloat16} $\mu$), cosine LR ($8\times10^{-5}\to8\times10^{-6}$, $5\%$ warmup), and batch $16{,}384$ tokens. Milestones run at $\{0,1\mathrm{M},3\mathrm{M},6\mathrm{M},8\mathrm{M}\}$ ($\{0,4\mathrm{M},8\mathrm{M}\}$ for \texttt{s2}) plus $12{,}000$-program alignment (\texttt{matched\_12k\_programs}). Decoding uses greedy $T=0.0$ for Pass@1 (plus $3$ samples at $T=0.6, p=0.95$ for Pass@4) with \texttt{max\_new\_tokens} $=512$ (ID, Stage~E, Track~2) and $1024$ (OOD-Scale).

\paragraph{Stage B: On-Policy Repair-SFT \& VIE.}
From $8\mathrm{M}$ \texttt{no-code} models, we sample $2$ trajectories ($T=0.7$) across $2{,}000$ \texttt{on\_policy} DAGs ($4{,}000$ rollouts, cap $1{,}500$ pairs) and train \texttt{R1\_Binary} (\texttt{FAIL}) vs.\ \texttt{R2\_Structured} (compact diagnostics $\le 96$ tokens) for up to $3$ active-masked repair turns ($\text{lr}=2\times10^{-5}\to2\times10^{-6}$, batch $8{,}192$). We measure $\mathrm{VIE} = (\text{Pass@3}_{R2} - \text{Pass@3}_{R1}) / (\bar{L}_{\mathrm{diag}}^{R2}/100)$.

\paragraph{Stage C: Low-VRAM Chunked GRPO.}
On $8\mathrm{M}$ \texttt{B\_nocode\_rs} and \texttt{B\_nocode\_st}, we run $10$ GRPO iterations ($32$ prompts/iter, $G=4$, $128$ rollouts/iter, $T=0.8$, \texttt{max\_new\_tokens}=256, $2$ epochs, $\text{lr}=10^{-5}$, $\epsilon=0.2$, Schulman K3 $\beta_{\text{KL}}=0.04$). \texttt{C1\_GRPO\_Binary} uses $\{1.0, 0.0\}$ reward; \texttt{C2\_GRPO\_Substructural\_Span} uses $\{1.0, 0.45, 0.15, 0.0\}$ rewards across $\{\text{Pass}, \text{Sem}, \text{RVR}, \text{Syn}\}$ and weights offending \texttt{ERR\_SUBSTRUCTURAL} spans by $w_t=2.0$ when group advantage $A_i < 0$.

\paragraph{Stage D: Residual-Stream Linear Probes.}
Over combined ID+OOD circuits ($n=160$), we extract line-end hidden states across layers $\{0,4,8,12,15\}$, split $70\%/30\%$ by \texttt{dag\_hash}, and fit $L_2$-ridge probes ($\lambda\in\{10^{-2},1,10^2\}$) \citep{alain2017probes,li2023othello,nanda2023linear} for per-channel state (\texttt{is\_live} in Rust, \texttt{needs\_reset} in Stim, \texttt{is\_active} in Python) across depth buckets $d_{1\text{--}4}, d_{5\text{--}8}, d_{9\text{--}14}$.

\paragraph{Hardware \& Pure-JAX Stack.}
Three language-isolated On-Demand \texttt{TPU~v5e} (\texttt{v5litepod-1}, $16\,\mathrm{GB}$ HBM) workers in \texttt{us-south1-a} ran Flax NNX + Optax with CPU-offloaded \texttt{float32} master weights/optimizer states and \texttt{bfloat16} compute ($4{,}368\,\mathrm{tok/s}$ Stim, $3{,}998\,\mathrm{tok/s}$ Rust; peak GRPO HBM $4.95$--$5.83\,\mathrm{GB}$; total wall times $3.84\,\mathrm{h}$ Rust, $3.17\,\mathrm{h}$ Stim).

\section{Empirical Results}

\subsection{H1: Verbosity Tax, Error Redistribution, and OOD RVR}

\begin{figure*}[t]
    \centering
    \includegraphics[width=\textwidth]{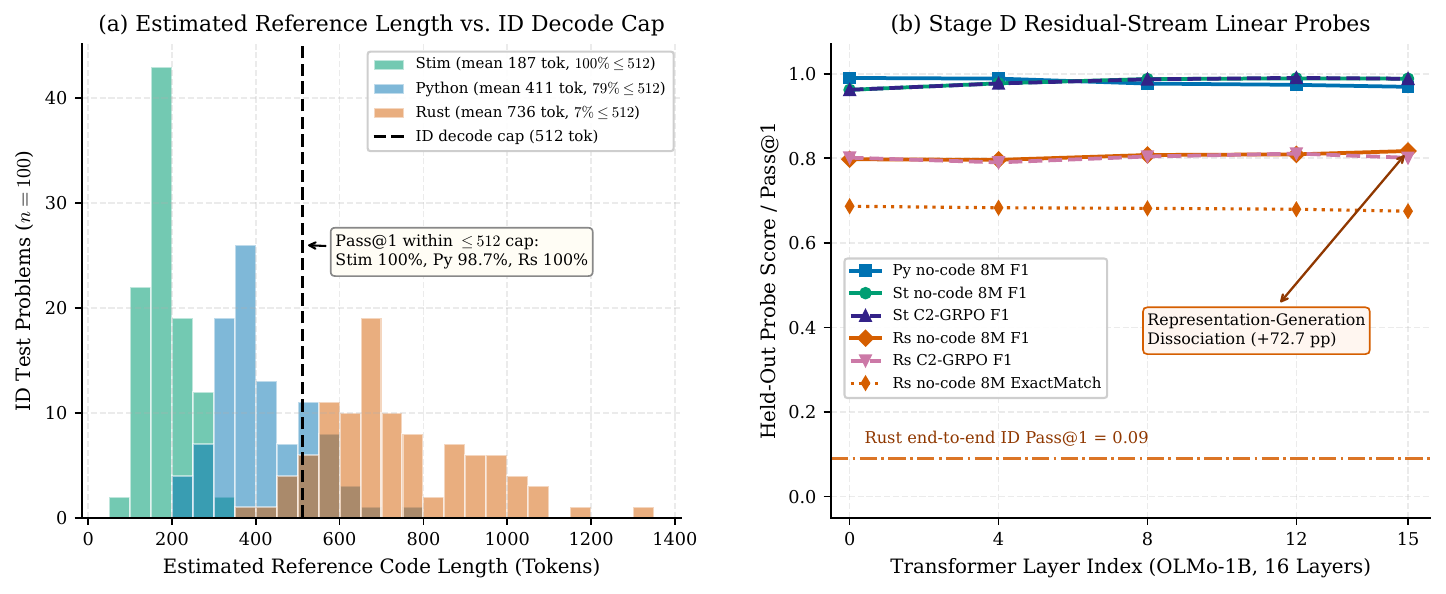}
    \caption{\textbf{Substructural Verbosity Tax and Representation--Generation Dissociation.} (a) Distribution of estimated canonical reference token lengths across ID-100 against the $512$-token decode cap: affine ownership creates a $3.9\times$ length tax over Stim. (b) Stage~D residual-stream linear probes across layers $\{0,4,8,12,15\}$: \texttt{B\_nocode\_rs\_8M} retains $81.7\%$ Macro-F1 ($67.5\%$ Exact Match) despite $9.0\%$ end-to-end Pass@1.}
    \label{fig:length_probes}
\end{figure*}

Across Table~\ref{tab:stage_a} and Figure~\ref{fig:stage_a}, all $t=0$ models score $0.000$. At $8\mathrm{M}$ tokens, raw Pass@1 orders as $\text{Stim } (1.000) > \text{Python } (0.790) > \text{Rust } (0.090)$ on \texttt{id\_test} (all pairwise exact McNemar $p < 10^{-5}$) and $0.317 > 0.167 > 0.000$ on \texttt{ood\_scale} (Stim vs.\ Python $p=0.00391$; two-seed Stim OOD mean $33.33\% \pm 2.36\%$ using sample SD $\mathrm{ddof}=1$).

\begin{table*}[t]
\centering
\caption{\textbf{Stage A Key Results Across Regimes, Matched Programs, and Priors.} Pass@1 includes $95\%$ bootstrap CIs ($10{,}000$ resamples). The $1$-program difference in Rust $8\mathrm{M}$ runs ($11{,}001$ vs.\ $11{,}002$) reflects packed-block boundary rounding.}
\label{tab:stage_a}
\small
\setlength{\tabcolsep}{4pt}
\begin{tabular}{llrrrrrrr}
\toprule
Branch (Prior $\to$ Lang) & Split & Tok (M) & Progs & Pass@1 [95\% CI] & Pass@4 & Syn & RVR & Sem \\
\midrule
\texttt{B\_nocode\_py} (Py) & \texttt{id\_test} & 4.87 & 12,000 & 0.790 \mbox{[0.710,\,0.870]} & 0.790 & 0.080 & 0.000 & 0.130 \\
\texttt{B\_nocode\_py} (Py) & \texttt{id\_test} & 8.00 & 19,675 & 0.790 \mbox{[0.710,\,0.870]} & 0.790 & 0.080 & 0.000 & 0.130 \\
\texttt{B\_nocode\_py} (Py) & \texttt{ood\_scale} & 4.87 & 12,000 & 0.183 \mbox{[0.100,\,0.283]} & 0.183 & 0.250 & 0.000 & 0.567 \\
\texttt{B\_nocode\_py} (Py) & \texttt{ood\_scale} & 8.00 & 19,675 & 0.167 \mbox{[0.083,\,0.267]} & 0.167 & 0.250 & 0.000 & 0.583 \\
\midrule
\texttt{B\_nocode\_rs} (Rs) & \texttt{id\_test} & 8.00 & 11,002 & 0.090 \mbox{[0.040,\,0.150]} & 0.090 & 0.910 & 0.000 & 0.000 \\
\texttt{B\_nocode\_rs} (Rs) & \texttt{id\_test} & 8.72 & 12,000 & 0.090 \mbox{[0.040,\,0.150]} & 0.090 & 0.910 & 0.000 & 0.000 \\
\texttt{B\_code\_rs} (\texttt{dolma1\_7}) & \texttt{id\_test} & 8.00 & 11,001 & 0.090 \mbox{[0.040,\,0.150]} & 0.090 & 0.910 & 0.000 & 0.000 \\
\texttt{B\_nocode\_rs} (Rs) & \texttt{ood\_scale} & 8.00 & 11,002 & 0.000 \mbox{[0.000,\,0.000]} & 0.000 & 1.000 & 0.000 & 0.000 \\
\midrule
\texttt{B\_nocode\_st} (St) & \texttt{id\_test} & 2.22 & 12,000 & 0.960 \mbox{[0.920,\,0.990]} & 0.990 & 0.000 & 0.030 & 0.010 \\
\texttt{B\_nocode\_st} (St) & \texttt{id\_test} & 8.00 & 43,306 & 1.000 \mbox{[1.000,\,1.000]} & 1.000 & 0.000 & 0.000 & 0.000 \\
\texttt{B\_nocode\_st} (St) & \texttt{ood\_scale} & 2.22 & 12,000 & 0.200 \mbox{[0.100,\,0.300]} & 0.200 & 0.000 & 0.683 & 0.117 \\
\texttt{B\_nocode\_st} (St) & \texttt{ood\_scale} & 8.00 & 43,306 & 0.317 \mbox{[0.200,\,0.433]} & 0.317 & 0.000 & 0.617 & 0.067 \\
\texttt{B\_nocode\_st\_s2} (St) & \texttt{ood\_scale} & 8.00 & 43,306 & 0.350 \mbox{[0.233,\,0.467]} & 0.350 & 0.000 & 0.417 & 0.233 \\
\texttt{B\_code\_st} (\texttt{dolma1\_7}) & \texttt{ood\_scale} & 3.00 & 16,256 & 0.350 \mbox{[0.233,\,0.467]} & 0.350 & 0.000 & 0.400 & 0.250 \\
\texttt{B\_code\_st} (\texttt{dolma1\_7}) & \texttt{ood\_scale} & 8.00 & 43,306 & 0.367 \mbox{[0.250,\,0.483]} & 0.367 & 0.000 & 0.350 & 0.283 \\
\texttt{B\_nomath\_st} (no-math) & \texttt{ood\_scale} & 8.00 & 43,306 & 0.300 \mbox{[0.183,\,0.417]} & 0.300 & 0.000 & 0.467 & 0.233 \\
\bottomrule
\end{tabular}
\end{table*}

\paragraph{Tokenization, Truncation Boundaries, and Error Redistribution.}
At \texttt{matched\_12k\_programs}, Stim ($2.22\mathrm{M}$ tokens, $184.9$ tok/prog) retains an ID lead over Python ($4.87\mathrm{M}$ tokens, $406.2$ tok/prog; $0.960$ vs.\ $0.790$, $p=7.6\times10^{-5}$), while their OOD-Scale accuracy ties ($0.200$ vs.\ $0.183$, $p=1.0$). Forensics on \texttt{id\_test} (Figure~\ref{fig:length_probes}a) prove that the Rust and Python ID ceilings stem from \textbf{a substructural verbosity tax}: canonical ID references average $187.3$ estimated tokens in Stim ($100/100 \le 512$), $410.7$ in Python ($79/100 \le 512$), and $736.1$ in Rust ($7/100 \le 512$). Within $\le 512$ estimated reference tokens, Rust scores $7/7$ ($100\%$) and Python $78/79$ ($98.7\%$); Rust's $2$ additional passing ID items had slightly higher estimated reference lengths ($\le 521.6$ estimated tokens, computed as characters divided by mean chars/token) while the model's generated valid completions strictly obeyed the hard $512$-token decode limit. Conversely, $1{,}500/1{,}500$ failed Rust rollouts triggered line-4 \texttt{unclosed delimiter} truncations at $934.9$ mean characters ($\approx 508$ tokens), and $242/304$ Python syntax errors were likewise unclosed truncations. Because $0/60$ OOD-Scale Rust references ($1{,}922.2$ mean tokens) fit inside $1{,}024$ tokens, non-truncated long-horizon Rust OOD behavior remains unobserved under fixed $512/1024$ caps.

Crucially, where syntax fits cleanly ($100\%$ of Stim OOD-Scale), \textbf{RVR ($61.7\%$) accounts for $37/41$ ($90.2\%$) of all failures} versus $6.7\%$ semantic errors. Equally revealing, Python's $0.0\%$ OOD-Scale RVR arises solely because Python lacks static move/linear checks: equivalent state-tracking errors surface instead as $58.3\%$ \texttt{ERR\_SEMANTIC} (plus $25.0\%$ truncation), closely matching Stim's $61.7\%$ RVR---demonstrating cross-paradigm \emph{error-type redistribution} rather than immunity to the state-tracking bottleneck.

\subsection{H2: Pretraining Prior Transfer Decoupling}
On Stim OOD-Scale, code-pretrained \texttt{dolma1\_7-1B} (\texttt{B\_code\_st}) reaches $35.0\%$ at $3\mathrm{M}$ tokens versus $15.0\%$ for \texttt{no-code} ($p=0.00183$) and $16.7\%$ for \texttt{no-math-code} ($p=0.00342$). At $8\mathrm{M}$, \texttt{B\_code\_st} reaches $36.7\%$ (halving RVR to $35.0\%$ vs.\ $61.7\%$ in \texttt{B\_nocode\_st}) while \texttt{B\_nocode\_st} ($31.7\%$) and \texttt{B\_nomath\_st} ($30.0\%$) narrow the gap ($p \ge 0.22$). On Track~2 ($n=40$), every checkpoint scores $0.000$ zero-shot (\texttt{track2\_qec\_d5}: $75\%$ syntax, $25\%$ RVR/semantic; \texttt{track2\_real}: $100\%$ syntax), serving as a clean cross-domain interface boundary control.

\subsection{H3: Repair Dead-Zones vs.\ GRPO Constraint Shaping}

\begin{figure*}[t]
    \centering
    \includegraphics[width=\textwidth]{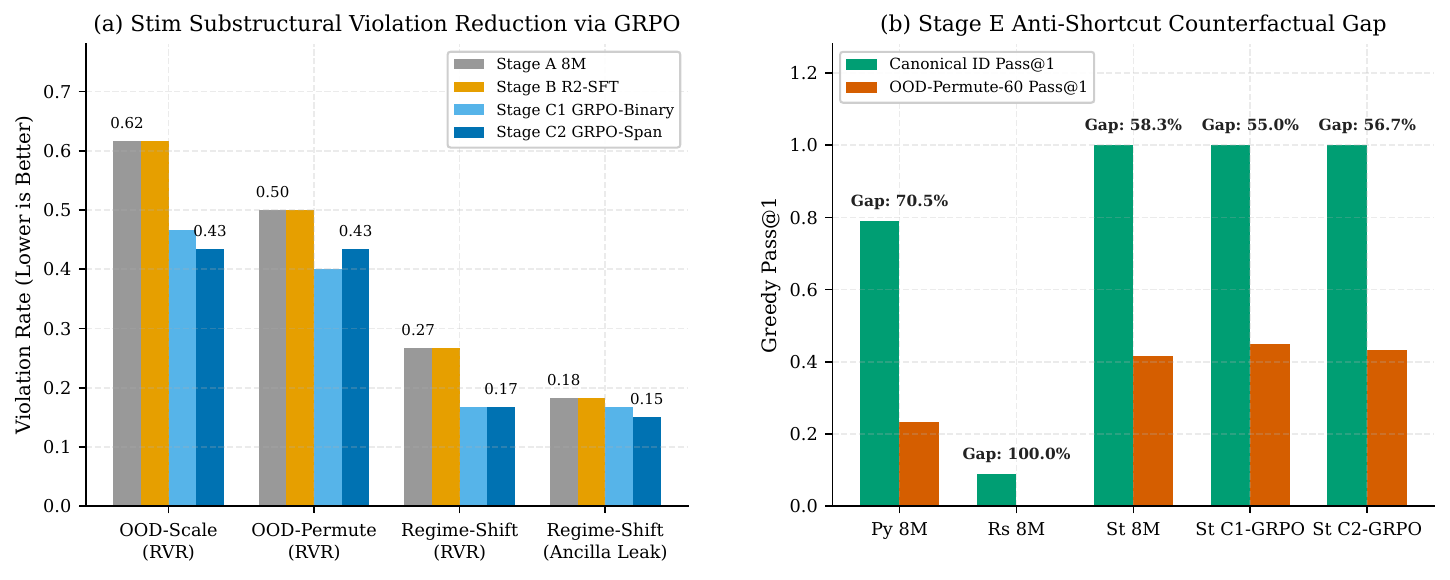}
    \caption{\textbf{GRPO Constraint Suppression and Anti-Shortcut Diagnostics.} (a) Stim Stage~C GRPO lowers substructural violations across OOD-Scale ($-18.3\,\mathrm{pp}$), OOD-Permute ($-10.0\,\mathrm{pp}$), Regime-Shift RVR ($-10.0\,\mathrm{pp}$), and ancilla-unreset leaks ($-3.3\,\mathrm{pp}$). (b) Permuting qubit indices and identifiers (\texttt{OOD-Permute-60}) causes $55.0\%$--$100\%$ relative Pass@1 drops.}
    \label{fig:grpo_shortcut}
\end{figure*}

Table~\ref{tab:stage_bc} separates Stage~B and Stage~C cleanly. Stage~B reveals a \textbf{dual-end failure boundary (Saturation \& Truncation Dead-Zones)}: Stim ID sampling is saturated ($2/4{,}000 = 0.05\%$ failures, both \texttt{NON\_DET\_DETECTOR}), yielding $1$ optimizer step and zero change; Rust is $100\%$ truncated ($1{,}500/1{,}500$ line-4 syntax errors), preventing SFT from completing long bodies; only intermediate Python ($632$ pairs: $304$ syntax, $328$ semantic) yields a slight single-turn gain ($78.0\%\to79.0\%$, $\mathrm{VIE}=0.041, p=1.0$ ID; $18.3\% \text{ R1}$ vs.\ $15.0\% \text{ R2}, p=0.50$ OOD).

\begin{table}[t]
\centering
\caption{\textbf{Stage B Repair-SFT and Stage C GRPO Results.} Stage~B reports Pass@1 $\to$ Pass@3\_repair and mean diagnostic tokens ($\bar{L}_d$).}
\label{tab:stage_bc}
\scriptsize
\setlength{\tabcolsep}{2.4pt}
\begin{tabular}{llrrrr}
\toprule
Model & Split & P@1 ($\to$ P@3) & RVR & Sem & $\bar{L}_d$ \\
\midrule
\multicolumn{6}{l}{\emph{Stage B: On-Policy Repair-SFT}} \\
\texttt{Py R1\_Binary} & \texttt{id\_test} & 0.780 $\to$ 0.780 & 0.000 & 0.140 & 1.0 \\
\texttt{Py R2\_Struct} & \texttt{id\_test} & 0.780 $\to$ 0.790 & 0.000 & 0.140 & 24.4 \\
\texttt{Py R1\_Binary} & \texttt{ood\_scale} & 0.183 $\to$ 0.183 & 0.000 & 0.567 & 1.0 \\
\texttt{Py R2\_Struct} & \texttt{ood\_scale} & 0.150 $\to$ 0.150 & 0.000 & 0.517 & 29.5 \\
\texttt{Rs R1\_Binary} & \texttt{id\_test} & 0.090 $\to$ 0.090 & 0.000 & 0.000 & 1.0 \\
\texttt{Rs R2\_Struct} & \texttt{id\_test} & 0.090 $\to$ 0.090 & 0.000 & 0.000 & 21.0 \\
\texttt{Rs R1\_Binary} & \texttt{ood\_scale} & 0.000 $\to$ 0.000 & 0.000 & 0.000 & 1.0 \\
\texttt{Rs R2\_Struct} & \texttt{ood\_scale} & 0.000 $\to$ 0.000 & 0.000 & 0.000 & 21.6 \\
\texttt{St R1\_Binary} & \texttt{id\_test} & 1.000 $\to$ 1.000 & 0.000 & 0.000 & 0.0 \\
\texttt{St R2\_Struct} & \texttt{id\_test} & 1.000 $\to$ 1.000 & 0.000 & 0.000 & 0.0 \\
\texttt{St R1\_Binary} & \texttt{ood\_scale} & 0.317 $\to$ 0.317 & 0.617 & 0.067 & 1.0 \\
\texttt{St R2\_Struct} & \texttt{ood\_scale} & 0.317 $\to$ 0.317 & 0.617 & 0.067 & 29.7 \\
\midrule
\multicolumn{6}{l}{\emph{Stage C: Low-VRAM GRPO ($10$ iterations, $G=4$)}} \\
\texttt{Rs C1\_GRPO} & \texttt{id\_test} & 0.090 & 0.000 & 0.000 & --- \\
\texttt{Rs C2\_GRPO} & \texttt{id\_test} & 0.090 & 0.000 & 0.000 & --- \\
\texttt{Rs C1\_GRPO} & \texttt{ood\_scale} & 0.000 & 0.000 & 0.000 & --- \\
\texttt{Rs C2\_GRPO} & \texttt{ood\_scale} & 0.000 & 0.000 & 0.000 & --- \\
\texttt{St 8M (Base)} & \texttt{ood\_scale} & 0.317 & 0.617 & 0.067 & --- \\
\texttt{St C1\_GRPO} & \texttt{ood\_scale} & 0.317 & \textbf{0.467} & 0.217 & --- \\
\texttt{St C2\_GRPO} & \texttt{ood\_scale} & 0.317 & \textbf{0.433} & 0.250 & --- \\
\bottomrule
\end{tabular}
\end{table}

On Stim Stage~C, $256$-token GRPO rollouts achieve $81.25\%$--$100\%$ pass rate and $0.0\%$--$6.25\%$ RVR ($3.1\%$--$6.25\%$ when non-zero; mean $2.11\%$). Across $10$ iterations, \textbf{GRPO reduces OOD-Scale RVR by $15.0\,\mathrm{pp}$ (\texttt{C1}: $0.617 \to 0.467$) and $18.3\,\mathrm{pp}$ (\texttt{C2}: $0.617 \to 0.433$)}, shifting failures into global stabilizer semantic mismatches ($0.067 \to 0.217$ and $0.250$; Figure~\ref{fig:grpo_shortcut}a). While \texttt{C2}'s hierarchical partial credit increases mean rollout reward on mixed groups ($0.8922$ vs.\ $0.8594$ at iter~$4$) and yields $3.4\,\mathrm{pp}$ lower OOD RVR than \texttt{C1}, both hold at $0.317$ Pass@1 ($n=60$, $p=1.0$). On Rust, the $256$-token rollout cap yields $0.0$ pass rate and $0.0$ reward in all $10$ iterations.

\subsection{Stage D: Mechanistic Probes \& Dissociation}
Probing $160$ combined DAGs (Table~\ref{tab:probes}, Figure~\ref{fig:length_probes}b) reveals near-ceiling tracking in Python ($0.990$ F1 at \texttt{L0}) and Stim ($0.989$--$0.990$ F1 at \texttt{L12}). Crucially, \texttt{B\_nocode\_rs\_8M} tracks affine liveness at \textbf{$0.817$ Macro-F1 ($0.675$ EM) at \texttt{L15}} ($0.979$ F1 on $d_{5\text{--}8}$), creating a $+72.7\,\mathrm{pp}$ \textbf{representation--generation dissociation} over $9.0\%$ ID Pass@1. Because Rust GRPO received zero rollout reward and zero group advantage across all $10$ iterations, deep-layer \texttt{C2\_GRPO\_rs} F1 matches baseline ($0.811$ vs.\ $0.817$), and the \texttt{L0} EM difference ($0.687 \to 0.746$) reflects ridge $\lambda$ selection ($1.0$ vs.\ $100.0$) rather than RL learning. Methodologically, teacher-forced probes reflect state encoding conditioned on ground-truth prefixes rather than autoregressive robustness.

\begin{table}[t]
\centering
\caption{\textbf{Stage D Residual-Stream Linear Probes (Best Layer).} Macro-F1 and Exact State Match (EM) across depth buckets.}
\label{tab:probes}
\small
\setlength{\tabcolsep}{2.4pt}
\begin{tabular}{llrrrrr}
\toprule
Model & Layer & F1 & EM & $d_{1\text{--}4}$ F1 & $d_{5\text{--}8}$ F1 & $d_{9\text{--}14}$ F1 \\
\midrule
\texttt{Py 8M} & \texttt{L0} & 0.990 & 0.937 & 0.989 & 0.992 & 0.990 \\
\texttt{Rs 8M} & \texttt{L15} & 0.817 & 0.675 & 0.944 & 0.979 & 0.733 \\
\texttt{Rs C2\_GRPO} & \texttt{L12} & 0.811 & 0.685 & 0.948 & 0.977 & 0.726 \\
\texttt{St 8M} & \texttt{L12} & 0.989 & 0.977 & 1.000 & 1.000 & 0.986 \\
\texttt{St C2\_GRPO} & \texttt{L12} & 0.990 & 0.980 & 1.000 & 1.000 & 0.988 \\
\bottomrule
\end{tabular}
\end{table}

\subsection{Stage E: Anti-Shortcut Counterfactuals}

Stage~E demonstrates substantial reliance on canonical indexing (Table~\ref{tab:shortcut}, Figure~\ref{fig:grpo_shortcut}b): \texttt{OOD-Permute-60} drops Python by $70.5\%$ ($0.790\to0.233$), Rust by $100\%$ ($0.090\to0.000$), and Stim by $58.3\%$ ($1.000\to0.417$), with GRPO improving Stim slightly ($0.450$ \texttt{C1}, $0.433$ \texttt{C2}) and lowering permuted RVR ($0.500\to0.400$--$0.433$). On \texttt{OOD-Regime-Shift-60}, Rust achieves $0.017$ ($0.033$ strict-move vs.\ $0.000$ \texttt{borrow\_peek}, $100\%$ missing borrow rate) and Stim $0.000$, yet Stim GRPO suppresses Regime-Shift RVR from $0.267$ to $0.167$ and ancilla leaks from $0.183$ to $0.150$ (\texttt{C2}).

\begin{table}[t]
\centering
\caption{\textbf{Stage E Counterfactuals ($n=60$).} \texttt{Spec} is \texttt{borrow\_peek} P@1 (Rust) or \texttt{ancilla\_unreset\_leak} (Stim). Regime-Shift applies only to constrained regimes (Rust/Stim).}
\label{tab:shortcut}
\scriptsize
\setlength{\tabcolsep}{2.8pt}
\begin{tabular}{lrrrrrr}
\toprule
Model & Perm & P-RVR & Gap & Reg P@1 & Reg RVR & Spec \\
\midrule
\texttt{Py 8M} & 0.233 & 0.000 & 0.705 & --- & --- & --- \\
\texttt{Rs 8M/R2/C1/C2} & 0.000 & 0.000 & 1.000 & 0.017 & 0.500 & 0.000 \\
\texttt{St 8M} & 0.417 & 0.500 & 0.583 & 0.000 & 0.267 & 0.183 \\
\texttt{St R2} & 0.417 & 0.500 & 0.583 & 0.000 & 0.267 & 0.183 \\
\texttt{St C1\_GRPO} & \textbf{0.450} & \textbf{0.400} & \textbf{0.550} & 0.000 & \textbf{0.167} & 0.167 \\
\texttt{St C2\_GRPO} & 0.433 & 0.433 & 0.567 & 0.000 & \textbf{0.167} & \textbf{0.150} \\
\bottomrule
\end{tabular}
\end{table}

\section{Controlled Same-Syntax Ladder: Rattle and AnTT}
\label{sec:rattle}

Cross-language comparisons among Python, Rust, and Stim necessarily vary surface syntax and tokenizer fertility alongside type-system rules, and Section~\ref{sec:benchmark}'s fixed $512$-token ID cap truncated $93\%$ of Rust references. To eliminate both confounds, we run a second controlled TPU~v5e experiment initializing identically from \texttt{DataDecide-dolma1\_7-no-code-1B} (\texttt{step69369-seed-default}) and building the real self-hosted Stage~3 \texttt{rattle} compiler and \texttt{antt} proof assistant \citep{anthropic2026rattle} (Apache-2.0 research preview; unmaintained and not security-audited).

\subsection{Same-Syntax Compilation, Proving, and Unconfounded Caps}
All four branches train independently for $8\mathrm{M}$ code tokens (plus exact \texttt{matched\_10k\_programs} alignment across all four) with identical optimizer hyperparameters and fine-grained completion-only cross-entropy loss logging (\texttt{train}, \texttt{val\_id}, \texttt{val\_ood}), decoded under \textbf{unconfounded caps} of $1{,}536$ (ID, fitting $100/100$ references in every branch) and $2{,}048$ (OOD-Scale; exact OLMo code lengths in Figure~\ref{fig:rattle_probes}a):
\begin{itemize}
    \item \textbf{\texttt{B\_nocode\_rs\_loss} (Unconfounded Rust):} Existing \texttt{qlib.rs} (\texttt{rustc edition 2024}); ID mean $736.2$ (max $1{,}340$), OOD mean $2{,}002.6$ ($37/60 \le 2{,}048$).
    \item \textbf{\texttt{B\_nocode\_rt\_aff} (Rattle-Affine):} Uses \texttt{\#![dialect(Rust)]} with move-only \texttt{Qubit} handles where implicit \texttt{Drop} is allowed; ID mean $751.2$ (max $1{,}355$, $+2.0\%$ vs.\ Rust), OOD mean $2{,}017.6$ ($35/60 \le 2{,}048$). Sanity checks confirm \texttt{drop\_linear} passes while \texttt{reuse\_moved} fails as \texttt{ERR\_SUBSTRUCTURAL} ($0.055\,\mathrm{s/task}$).
    \item \textbf{\texttt{B\_nocode\_rt\_lin} (Rattle-Linear):} Plain Rattle linear no-\texttt{Drop} \texttt{Qubit}, \texttt{Ancilla}, and \texttt{EntangledAncilla} handles consumed via \texttt{finish\_linear}; ID mean $766.6$ (max $1{,}415$, $+4.1\%$), OOD mean $2{,}070.3$ ($30/60 \le 2{,}048$). Both \texttt{reuse\_moved} and \texttt{drop\_linear} fail as \texttt{ERR\_SUBSTRUCTURAL} ($0.057\,\mathrm{s/task}$).
    \item \textbf{\texttt{B\_nocode\_rt\_con} (Rattle-Contract + AnTT):} Pure \texttt{core}-only \texttt{\#![targets("x86\_64-linux")]} \texttt{\#![total]} module with fixed \texttt{[OpRec; 512]} buffer and formally proved \texttt{ensures \{result.0.\allowbreak entangled\_count $\equiv 0 \times$ result.0.\allowbreak meas\_count $\equiv k$\}} discharged live via \texttt{rattle interface/\allowbreak contracts/\allowbreak theorem} with pre-proved \texttt{qlib\_contract}; ID mean $843.6$ (max $1{,}492$, $+14.6\%$), OOD mean $2{,}147.3$ ($23/60 \le 2{,}048$). Sanity checks confirm \texttt{bad\_contract} triggers \texttt{ERR\_CONTRACT} ($2.46\,\mathrm{s/task}$ live AnTT proof; \texttt{check\_linear=False} on Stim oracle so type/proof errors stay separated from \texttt{ERR\_SEMANTIC}).
\end{itemize}

\begin{figure*}[t]
    \centering
    \includegraphics[width=\textwidth]{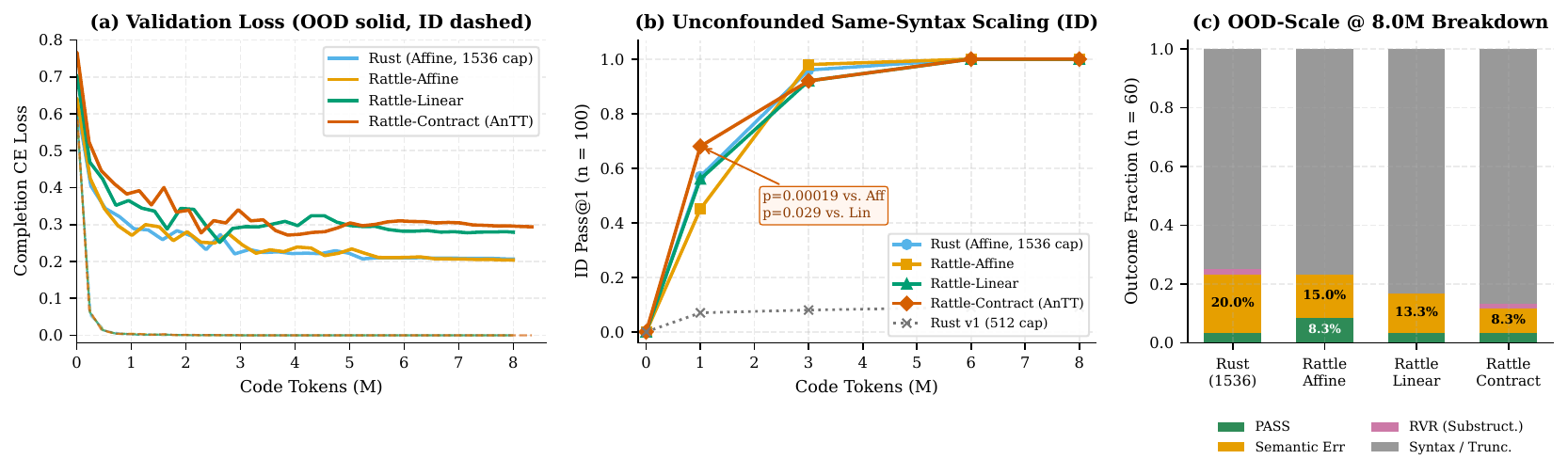}
    \caption{\textbf{Unconfounded Rust and Same-Syntax Rattle + AnTT Scaling.} (a) Completion-only CE validation loss on \texttt{ood\_scale} (solid) and \texttt{id\_test} (dashed); minor negative values down to $-0.0005$ near zero from \texttt{bfloat16} rounding are clipped at $0$ for display. (b) ID Pass@1 ($n=100$) under $1{,}536$-token decode cap versus the truncated v1 Rust baseline ($512$ cap, dotted). At $1.0\mathrm{M}$ tokens, \texttt{Rattle-Contract} reaches $68.0\%$ (exact McNemar $p=0.00019$ vs.\ Affine, $p=0.029$ vs.\ Linear). (c) OOD-Scale outcome breakdown at $8.0\mathrm{M}$ tokens ($n=60$): semantic error rates decrease monotonically as static guarantees tighten ($20.0\% \to 15.0\% \to 13.3\% \to 8.3\%$).}
    \label{fig:rattle_scaling}
\end{figure*}

\begin{table*}[t]
\centering
\caption{\textbf{Same-Syntax Rattle Ladder and Unconfounded Rust Control ($1{,}536/2{,}048$ Decode Caps).} All four branches share \texttt{no-code-1B}. \texttt{Con} is \texttt{ERR\_CONTRACT} rate; \texttt{Ver} is mean verifier latency per completion. The footer summarizes $6\mathrm{M}$--$8\mathrm{M}$ ID saturation and \texttt{OOD-Permute-60} Pass@1; Stage~D probes appear in Figure~\ref{fig:rattle_probes}b and Table~\ref{tab:app_rattle_probes}. Note on classifier telemetry: at $t=0$, untrained prompt echoes containing \texttt{entangled\_count}/\texttt{meas\_count} triggered the contract regex ($0.940$ ID / $0.767$ OOD) despite being pure syntax failures (see Section~\ref{sec:rattle}).}
\label{tab:rattle_main}
\small
\setlength{\tabcolsep}{3.5pt}
\begin{tabular}{llrrrrrrrrr}
\toprule
Branch (Regime) & Split & Tok (M) & Progs & P@1 [95\% CI] & Syn & RVR & Con & Sem & Val Loss & Ver (s) \\
\midrule
\texttt{rs\_loss} (Rust, 1536) & \texttt{id\_test} & 1.00 & 1,381 & 0.570 \mbox{[0.47,\,0.66]} & 0.090 & 0.020 & --- & 0.320 & 0.0030 & 0.328 \\
\texttt{rt\_aff} (Affine) & \texttt{id\_test} & 1.00 & 1,351 & 0.450 \mbox{[0.35,\,0.55]} & 0.120 & 0.030 & --- & 0.400 & 0.0036 & 0.118 \\
\texttt{rt\_lin} (Linear) & \texttt{id\_test} & 1.00 & 1,329 & 0.560 \mbox{[0.46,\,0.66]} & 0.280 & 0.010 & --- & 0.150 & 0.0045 & 0.088 \\
\texttt{rt\_con} (AnTT) & \texttt{id\_test} & 1.00 & 1,208 & \textbf{0.680} \mbox{[0.59,\,0.77]} & \textbf{0.000} & 0.040 & \textbf{0.000} & 0.280 & \textbf{0.0021} & 3.891 \\
\midrule
\texttt{rs\_loss} (Rust, 1536) & \texttt{id\_test} & 3.00 & 4,136 & 0.960 \mbox{[0.92,\,0.99]} & 0.000 & 0.000 & --- & 0.040 & $-0.0001$ & 0.237 \\
\texttt{rt\_aff} (Affine) & \texttt{id\_test} & 3.00 & 4,052 & \textbf{0.980} \mbox{[0.95,\,1.00]} & 0.000 & 0.000 & --- & 0.020 & $-0.0004$ & 0.135 \\
\texttt{rt\_lin} (Linear) & \texttt{id\_test} & 3.00 & 3,977 & 0.920 \mbox{[0.86,\,0.97]} & 0.000 & 0.000 & --- & 0.080 & 0.0004 & 0.133 \\
\texttt{rt\_con} (AnTT) & \texttt{id\_test} & 3.00 & 3,613 & 0.920 \mbox{[0.86,\,0.97]} & 0.000 & 0.000 & 0.000 & 0.080 & $-0.0001$ & 2.689 \\
\midrule
\texttt{rs\_loss} (Rust, 2048) & \texttt{ood\_scale} & 8.00 & 11,000 & 0.033 \mbox{[0.00,\,0.08]} & 0.750 & 0.017 & --- & 0.200 & 0.2070 & 0.067 \\
\texttt{rt\_aff} (Affine) & \texttt{ood\_scale} & 8.00 & 10,772 & \textbf{0.083} \mbox{[0.02,\,0.17]} & 0.767 & 0.000 & --- & 0.150 & \textbf{0.2040} & 0.038 \\
\texttt{rt\_lin} (Linear) & \texttt{ood\_scale} & 8.00 & 10,574 & 0.033 \mbox{[0.00,\,0.08]} & 0.833 & 0.000 & --- & 0.133 & 0.2794 & 0.030 \\
\texttt{rt\_con} (AnTT) & \texttt{ood\_scale} & 8.00 & 9,606 & 0.033 \mbox{[0.00,\,0.08]} & 0.867 & 0.017 & \textbf{0.000} & \textbf{0.083} & 0.2963 & 0.358 \\
\midrule
\multicolumn{11}{p{0.92\textwidth}}{\footnotesize\emph{All four hit \texttt{id\_test} $=1.000$ ($100/100$, incl.\ AnTT proofs at $2.69\,\mathrm{s/task}$) at $6\mathrm{M}$, $10\mathrm{k}$, and $8\mathrm{M}$. \texttt{Perm-60} $=0.000$ on all Rattle runs (\texttt{rt\_con}: $0.05$ Con, $0.95$ Syn).}} \\
\bottomrule
\end{tabular}
\end{table*}

\subsection{Empirical Results: Unconfounded Rust, Early Contract Gain, and OOD Trade-Offs}
\begin{figure*}[t]
    \centering
    \includegraphics[width=\textwidth]{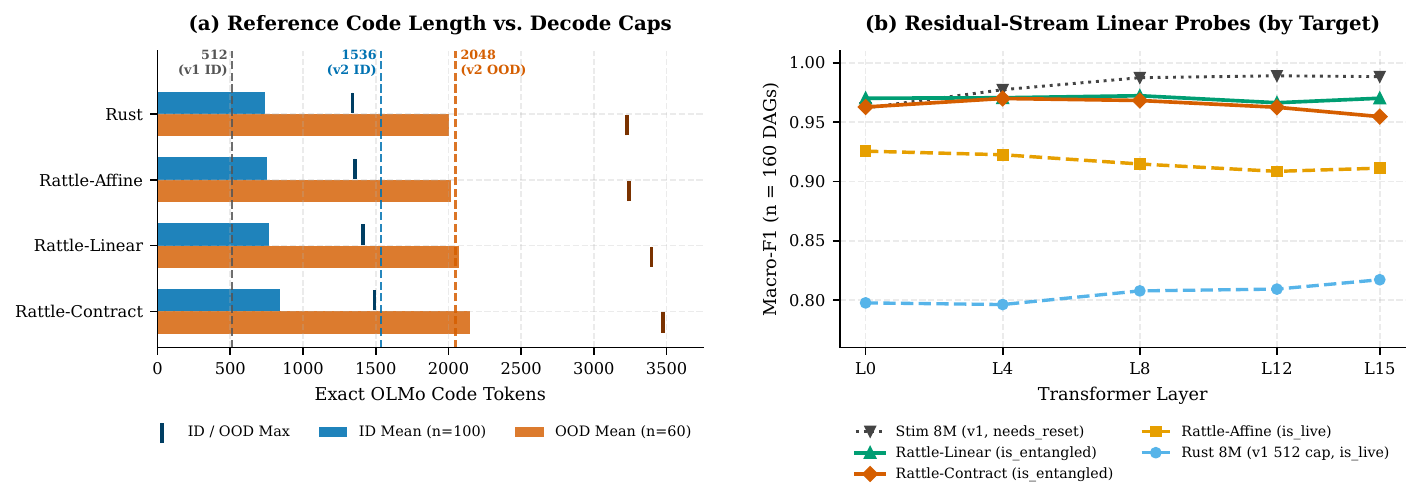}
    \caption{\textbf{Exact OLMo Token Lengths and Stage~D Layer-Wise Probes.} (a) Exact tokenized reference lengths across \texttt{id\_test} ($n=100$) and \texttt{ood\_scale} ($n=60$) versus v1 ($512$) and v2 ($1{,}536/2{,}048$) decode caps; $100/100$ ID programs fit inside $1{,}536$ tokens in all four branches, whereas $23$--$37$ of $60$ OOD programs fit inside $2{,}048$. (b) Layer-wise linear probe Macro-F1 across $n=160$ DAGs; solid curves probe ancilla \texttt{is\_entangled}, dashed curves probe qubit \texttt{is\_live}, and dotted curves probe Stim \texttt{needs\_reset}.}
    \label{fig:rattle_probes}
\end{figure*}

Table~\ref{tab:rattle_main} and Figure~\ref{fig:rattle_scaling} establish four crisp findings from the controlled ladder:
\begin{enumerate}
    \item \textbf{Unconfounded Rust confirms v1's truncation diagnosis:} Raising the ID cap from $512$ to $1{,}536$ tokens jumps zero-code Rust from $9.0\%$ to $57.0\%$ at $1.0\mathrm{M}$, $96.0\%$ at $3.0\mathrm{M}$, and \textbf{$100\%$ ($100/100$) at $6.0\mathrm{M}$, $10\mathrm{k}$ ($7.28\mathrm{M}$), and $8.0\mathrm{M}$ tokens}, proving that affine ownership is fully learnable in-distribution once verbosity is accommodated.
    \item \textbf{Explicit AnTT contracts accelerate early ID convergence:} At $1.0\mathrm{M}$ tokens---despite seeing \emph{fewer} distinct programs ($1{,}208$ vs.\ $1{,}329$--$1{,}381$)---\texttt{Rattle-Contract} hits \textbf{$68.0\%$ ID Pass@1} with \textbf{$0.0\%$ syntax errors}, $0.0\%$ contract failures, and the lowest ID validation loss ($0.0021$), significantly outperforming \texttt{Rattle-Affine} ($45.0\%$, exact McNemar $p=0.00019$) and \texttt{Rattle-Linear} ($56.0\%$, $p=0.029$), and trending above Rust ($57.0\%$, $p=0.071$). By $6.0\mathrm{M}$ and $8.0\mathrm{M}$ tokens, all four saturate ID at $100\%$, with $100/100$ \texttt{rt\_con} completions passing full live AnTT formal theorem checking ($2.69$--$2.70\,\mathrm{s/task}$).
    \item \textbf{OOD length--constraint trade-off:} At $8.0\mathrm{M}$ tokens on \texttt{ood\_scale} (where $23$--$37$ of $60$ references fit inside $2{,}048$ tokens), \textbf{semantic error rate declines monotonically} as constraints tighten: $20.0\%$ (Rust) $\to 15.0\%$ (Affine) $\to 13.3\%$ (Linear) $\to \mathbf{8.3\%}$ (Contract). Simultaneously, added linear/contract boilerplate increases OOD syntax/truncation rates ($75.0\% \to 86.7\%$) and OOD validation loss ($0.2040$ Affine / $0.2070$ Rust vs.\ $0.2794$ Linear / $0.2963$ Contract), leaving \texttt{Rattle-Affine} numerically ahead on OOD Pass@1 ($8.3\%$ [$5/60$] vs.\ $3.3\%$ [$2/60$], pairwise $p \in [0.25, 0.375]$).
    \item \textbf{Stage~D probes, Stage~E collapse, and saturated AnTT GRPO:} Figure~\ref{fig:rattle_probes}b plots layer-wise residual-stream probes (noting distinct target definitions: \texttt{is\_live} over $W{+}K_{\text{anc}}$ qubits for Affine vs.\ \texttt{is\_entangled} over $K_{\text{anc}}$ ancillas for Linear/Contract). \texttt{Rattle-Affine} achieves $0.9255$ Macro-F1 ($0.8808$ EM) at \texttt{L0}---substantially above v1's truncated Rust ($0.8172$ F1, $0.6749$ EM)---while \texttt{Rattle-Linear} peaks at \texttt{L8} ($0.9722$ F1, $0.9507$ EM) and \texttt{Rattle-Contract} reaches near-identical accuracy \textbf{four layers earlier at \texttt{L4}} ($0.9699$ F1, $0.9478$ EM). Yet under \texttt{OOD-Permute-60}, every Rattle model (including \texttt{rt\_lin\_C2\_GRPO}) collapses to \textbf{$0.000$ Pass@1} (\texttt{rt\_con}: $0.05$ \texttt{ERR\_CONTRACT}, $0.95$ \texttt{ERR\_SYNTAX}). Finally, $10$-iteration GRPO ($G=4, 16$ prompts/iter, \texttt{max\_new}=1{,}024) demonstrates live end-to-end AnTT-verified RLVR execution (\texttt{rt\_lin} $77.8\,\mathrm{s/iter}$, \texttt{rt\_con} $118.1\,\mathrm{s/iter}$): because \texttt{train\_dags[:1200]} is already saturated at $8.0\mathrm{M}$, all $640/640$ rollouts per branch pass with $1.000$ reward, $0.000$ RVR, $0.000$ contract failure, and zero active variance (\texttt{n\_active\_rollouts=0}).
\end{enumerate}

\paragraph{Verifier-Taxonomy \& Rounding Audit.}
Auditing raw stderr strings exposes two measurement edge cases reported transparently for reproducibility: (i) at $t=0$, untrained prompt echoes containing \texttt{entangled\_count} or \texttt{meas\_count} matched \texttt{\_CONTRACT\_PATTERNS} before syntax fallback, inflating nominal \texttt{rt\_con} $t=0$ \texttt{ERR\_CONTRACT} ($0.940$ ID, $0.767$ OOD) on pure syntax failures; (ii) at $1.0\mathrm{M}$ \texttt{ood\_scale}, \texttt{rt\_con}'s $0.600$ nominal RVR largely reflects array-destructuring arity errors (\texttt{this pattern should have 8 parts} against \texttt{[Qubit; 8]}) matching the \texttt{Qubit} regex rule rather than post-move reuse. In addition, \texttt{bfloat16} rounding in \texttt{softmax\_cross\_entropy} produces small negative CE values down to $-0.0005$ once ID loss converges to zero.

\section{Discussion \& Limitations}
Our combined cross-language and same-syntax results establish four methodological guidelines for substructural LLM evaluation: (1) \textbf{token-budget symmetry is not computational symmetry}---raising Rust's ID cap from $512$ to $1{,}536$ flips Pass@1 from $9.0\%$ to $100\%$, and OOD Rust/Rattle still require $3{,}500+$ tokens for full coverage; (2) \textbf{contract scaffolds reshape early learning and error modes}---AnTT-proved \texttt{requires}/\texttt{ensures} signatures speed $1\mathrm{M}$ convergence and cut $8\mathrm{M}$ OOD semantic errors to $8.3\%$, though longer headers raise OOD truncation and val loss; (3) \textbf{short-horizon GRPO shapes local invariants only when rollouts are unsaturated}---OOD-difficulty curricula or multi-turn RLVR are required both to turn Stim RVR reductions into Pass@1 gains and to avoid zero-variance saturation in Rattle/AnTT GRPO; and (4) \textbf{canonical indexing invites brittle shortcuts} across every tested language and proof regime (\texttt{OOD-Permute-60} $=0.0\%$ on Rust and all three Rattle variants). Scope is bounded to $1\mathrm{B}$ models, $n\in\{100,60\}$ test sets, Rattle's unmaintained research-preview compiler, and single-seed runs on the Rattle ladder.

\section{Conclusion}
Using a $100\%$ semantically isomorphic stabilizer DAG benchmark on TPU~v5e, we showed that affine ownership's $3.9\times$ token verbosity tax drives truncated failures at $512$ tokens despite $81.7\%$ latent liveness tracking, while unconfounded linear Stim circuits expose RVR ($61.7\%$) as the primary OOD bottleneck and GRPO suppresses RVR by up to $18.3\,\mathrm{pp}$. Adding a controlled same-syntax ladder in Anthropic's Rattle compiler and AnTT proof assistant alongside unconfounded $1{,}536/2{,}048$-cap Rust demonstrates that (i) Rust achieves $100\%$ ID Pass@1 by $6\mathrm{M}$ tokens once unclipped, (ii) \textbf{Rattle-Contract} reaches $68.0\%$ ID Pass@1 at $1.0\mathrm{M}$ ($p=0.00019$ vs.\ Affine; $p=0.029$ vs.\ Linear) and cuts $8\mathrm{M}$ OOD semantic errors monotonically from $20.0\%$ to $8.3\%$, (iii) live AnTT formal theorem proving integrates cleanly inside end-to-end RLVR loops ($640/640$ proved rollouts), and (iv) permutation shortcuts remain unbroken ($0.0\%$) without randomized training curricula.

\clearpage
\section*{Impact Statement}
This work develops controlled benchmarks and formal verifier protocols for evaluating resource safety and stabilizer circuit synthesis in $1\mathrm{B}$ language models using classical simulation only. It poses no physical quantum hardware risks and encourages safer compiler-verified code generation.

\section*{AI Disclosure Statement}
AI coding and writing assistance was used for pipeline engineering scaffolding, LaTeX formatting, and statistical table verification under full author supervision; all experimental runs, logs, statistical tests, and scientific claims were verified directly from recorded outputs.

\bibliographystyle{plainnat}
\bibliography{references}

\clearpage
\onecolumn
\appendix
\section{Complete Stage A--E Checkpoint Metrics}
\label{app:all_metrics}
Tables~\ref{tab:app_py}, \ref{tab:app_rs}, and \ref{tab:app_st} report every individual evaluated checkpoint row from \texttt{results\_checkpoints.jsonl} across the Python ($18$ rows), Rust ($48$ rows), and Stim ($59$ rows) TPU~v5e workers ($125$ rows total). Stage codes abbreviate \texttt{A} (\texttt{A}), \texttt{A (12k)} (\texttt{matched\_12k\_programs}), \texttt{R1\_bin}/\texttt{R2\_str} (Stage~B \texttt{R1\_Binary}/\texttt{R2\_Structured}), \texttt{C1\_bin}/\texttt{C2\_span} (Stage~C \texttt{C1\_GRPO\_Binary}/\texttt{C2\_GRPO\_Substructural\_Span}), and \texttt{E\_8M}/\texttt{E\_R2}/\texttt{E\_C1}/\texttt{E\_C2} (Stage~E counterfactuals on the $8\mathrm{M}$/terminal, \texttt{R2}, \texttt{C1}, and \texttt{C2} checkpoints). Stage~E evaluates counterfactual \texttt{Pass@1}, \texttt{RVR}, and regime-specific diagnostics without separate \texttt{Syn}/\texttt{Sem} decomposition, marked \texttt{---}.

{\scriptsize
\setlength{\tabcolsep}{3pt}
\begin{longtable}{lllrrrrrrrr}
\caption{Complete Python Worker Metrics ($18$ checkpoint rows).} \label{tab:app_py} \\
\toprule
Run & Stage & Split & Tok(M) & Progs & P@1 & P@4 & P@3rep & Syn & RVR & Sem \\
\midrule
\endfirsthead
\toprule
Run & Stage & Split & Tok(M) & Progs & P@1 & P@4 & P@3rep & Syn & RVR & Sem \\
\midrule
\endhead
\bottomrule
\endfoot
\texttt{B\_nocode\_py} & \texttt{A} & \texttt{id\_test} & 0.00 & 0 & 0.000 & 0.000 & 0.000 & 0.870 & 0.000 & 0.130 \\
\texttt{B\_nocode\_py} & \texttt{A} & \texttt{ood\_scale} & 0.00 & 0 & 0.000 & 0.000 & 0.000 & 1.000 & 0.000 & 0.000 \\
\texttt{B\_nocode\_py} & \texttt{A} & \texttt{id\_test} & 1.00 & 2,488 & 0.770 & 0.770 & 0.770 & 0.070 & 0.000 & 0.160 \\
\texttt{B\_nocode\_py} & \texttt{A} & \texttt{ood\_scale} & 1.00 & 2,488 & 0.067 & 0.067 & 0.067 & 0.133 & 0.000 & 0.800 \\
\texttt{B\_nocode\_py} & \texttt{A} & \texttt{id\_test} & 3.00 & 7,387 & 0.790 & 0.790 & 0.790 & 0.080 & 0.000 & 0.130 \\
\texttt{B\_nocode\_py} & \texttt{A} & \texttt{ood\_scale} & 3.00 & 7,387 & 0.083 & 0.083 & 0.083 & 0.217 & 0.000 & 0.700 \\
\texttt{B\_nocode\_py} & \texttt{A (12k)} & \texttt{id\_test} & 4.87 & 12,000 & 0.790 & 0.790 & 0.790 & 0.080 & 0.000 & 0.130 \\
\texttt{B\_nocode\_py} & \texttt{A (12k)} & \texttt{ood\_scale} & 4.87 & 12,000 & 0.183 & 0.183 & 0.183 & 0.250 & 0.000 & 0.567 \\
\texttt{B\_nocode\_py} & \texttt{A} & \texttt{id\_test} & 6.00 & 14,784 & 0.790 & 0.790 & 0.790 & 0.080 & 0.000 & 0.130 \\
\texttt{B\_nocode\_py} & \texttt{A} & \texttt{ood\_scale} & 6.00 & 14,784 & 0.150 & 0.150 & 0.150 & 0.217 & 0.000 & 0.633 \\
\texttt{B\_nocode\_py} & \texttt{A} & \texttt{id\_test} & 8.00 & 19,675 & 0.790 & 0.790 & 0.790 & 0.080 & 0.000 & 0.130 \\
\texttt{B\_nocode\_py} & \texttt{A} & \texttt{ood\_scale} & 8.00 & 19,675 & 0.167 & 0.167 & 0.167 & 0.250 & 0.000 & 0.583 \\
\texttt{B\_nocode\_py} & \texttt{A} & \texttt{track2\_real\_python} & 8.00 & 19,675 & 0.000 & 0.000 & 0.000 & 1.000 & 0.000 & 0.000 \\
\texttt{B\_nocode\_py} & \texttt{R1\_bin} & \texttt{id\_test} & 8.00 & 19,675 & 0.780 & 0.780 & 0.780 & 0.080 & 0.000 & 0.140 \\
\texttt{B\_nocode\_py} & \texttt{R1\_bin} & \texttt{ood\_scale} & 8.00 & 19,675 & 0.183 & 0.183 & 0.183 & 0.250 & 0.000 & 0.567 \\
\texttt{B\_nocode\_py} & \texttt{R2\_str} & \texttt{id\_test} & 8.00 & 19,675 & 0.780 & 0.780 & 0.790 & 0.080 & 0.000 & 0.140 \\
\texttt{B\_nocode\_py} & \texttt{R2\_str} & \texttt{ood\_scale} & 8.00 & 19,675 & 0.150 & 0.150 & 0.150 & 0.333 & 0.000 & 0.517 \\
\texttt{B\_nocode\_py} & \texttt{E\_8M} & \texttt{ood\_permute\_60} & 8.00 & 19,675 & 0.233 & 0.233 & 0.233 & --- & 0.000 & --- \\
\end{longtable}

\begin{longtable}{lllrrrrrrrr}
\caption{Complete Rust Worker Metrics ($48$ checkpoint rows). Post-12k \texttt{B\_nocode\_rs} evaluations (\texttt{track2}, \texttt{R1/R2}, \texttt{C1/C2}, \texttt{E\_*}) continue from the terminal \texttt{matched\_12k\_programs} checkpoint ($8.72\mathrm{M}$ code tokens, $12{,}000$ programs; saved under nominal \texttt{ckpt\_8000000}).} \label{tab:app_rs} \\
\toprule
Run & Stage & Split & Tok(M) & Progs & P@1 & P@4 & P@3rep & Syn & RVR & Sem \\
\midrule
\endfirsthead
\toprule
Run & Stage & Split & Tok(M) & Progs & P@1 & P@4 & P@3rep & Syn & RVR & Sem \\
\midrule
\endhead
\bottomrule
\endfoot
\texttt{B\_nocode\_rs} & \texttt{A} & \texttt{id\_test} & 0.00 & 0 & 0.000 & 0.000 & 0.000 & 1.000 & 0.000 & 0.000 \\
\texttt{B\_nocode\_rs} & \texttt{A} & \texttt{ood\_scale} & 0.00 & 0 & 0.000 & 0.000 & 0.000 & 1.000 & 0.000 & 0.000 \\
\texttt{B\_nocode\_rs} & \texttt{A} & \texttt{id\_test} & 1.00 & 1,381 & 0.070 & 0.080 & 0.070 & 0.910 & 0.010 & 0.010 \\
\texttt{B\_nocode\_rs} & \texttt{A} & \texttt{ood\_scale} & 1.00 & 1,381 & 0.000 & 0.000 & 0.000 & 1.000 & 0.000 & 0.000 \\
\texttt{B\_nocode\_rs} & \texttt{A} & \texttt{id\_test} & 3.00 & 4,136 & 0.080 & 0.090 & 0.080 & 0.910 & 0.000 & 0.010 \\
\texttt{B\_nocode\_rs} & \texttt{A} & \texttt{ood\_scale} & 3.00 & 4,136 & 0.000 & 0.000 & 0.000 & 1.000 & 0.000 & 0.000 \\
\texttt{B\_nocode\_rs} & \texttt{A} & \texttt{id\_test} & 6.00 & 8,260 & 0.090 & 0.090 & 0.090 & 0.910 & 0.000 & 0.000 \\
\texttt{B\_nocode\_rs} & \texttt{A} & \texttt{ood\_scale} & 6.00 & 8,260 & 0.000 & 0.000 & 0.000 & 1.000 & 0.000 & 0.000 \\
\texttt{B\_nocode\_rs} & \texttt{A} & \texttt{id\_test} & 8.00 & 11,002 & 0.090 & 0.090 & 0.090 & 0.910 & 0.000 & 0.000 \\
\texttt{B\_nocode\_rs} & \texttt{A} & \texttt{ood\_scale} & 8.00 & 11,002 & 0.000 & 0.000 & 0.000 & 1.000 & 0.000 & 0.000 \\
\texttt{B\_nocode\_rs} & \texttt{A (12k)} & \texttt{id\_test} & 8.72 & 12,000 & 0.090 & 0.090 & 0.090 & 0.910 & 0.000 & 0.000 \\
\texttt{B\_nocode\_rs} & \texttt{A (12k)} & \texttt{ood\_scale} & 8.72 & 12,000 & 0.000 & 0.000 & 0.000 & 1.000 & 0.000 & 0.000 \\
\texttt{B\_nocode\_rs} & \texttt{A} & \texttt{track2\_real\_rust} & 8.72 & 12,000 & 0.000 & 0.000 & 0.000 & 1.000 & 0.000 & 0.000 \\
\texttt{B\_code\_rs} & \texttt{A} & \texttt{id\_test} & 0.00 & 0 & 0.000 & 0.000 & 0.000 & 1.000 & 0.000 & 0.000 \\
\texttt{B\_code\_rs} & \texttt{A} & \texttt{ood\_scale} & 0.00 & 0 & 0.000 & 0.000 & 0.000 & 1.000 & 0.000 & 0.000 \\
\texttt{B\_code\_rs} & \texttt{A} & \texttt{id\_test} & 1.00 & 1,381 & 0.090 & 0.090 & 0.090 & 0.900 & 0.000 & 0.010 \\
\texttt{B\_code\_rs} & \texttt{A} & \texttt{ood\_scale} & 1.00 & 1,381 & 0.000 & 0.000 & 0.000 & 1.000 & 0.000 & 0.000 \\
\texttt{B\_code\_rs} & \texttt{A} & \texttt{id\_test} & 3.00 & 4,136 & 0.090 & 0.090 & 0.090 & 0.910 & 0.000 & 0.000 \\
\texttt{B\_code\_rs} & \texttt{A} & \texttt{ood\_scale} & 3.00 & 4,136 & 0.000 & 0.000 & 0.000 & 1.000 & 0.000 & 0.000 \\
\texttt{B\_code\_rs} & \texttt{A} & \texttt{id\_test} & 6.00 & 8,260 & 0.090 & 0.090 & 0.090 & 0.910 & 0.000 & 0.000 \\
\texttt{B\_code\_rs} & \texttt{A} & \texttt{ood\_scale} & 6.00 & 8,260 & 0.000 & 0.000 & 0.000 & 1.000 & 0.000 & 0.000 \\
\texttt{B\_code\_rs} & \texttt{A} & \texttt{id\_test} & 8.00 & 11,001 & 0.090 & 0.090 & 0.090 & 0.910 & 0.000 & 0.000 \\
\texttt{B\_code\_rs} & \texttt{A} & \texttt{ood\_scale} & 8.00 & 11,001 & 0.000 & 0.000 & 0.000 & 1.000 & 0.000 & 0.000 \\
\texttt{B\_code\_rs} & \texttt{A} & \texttt{track2\_real\_rust} & 8.00 & 11,001 & 0.000 & 0.000 & 0.000 & 1.000 & 0.000 & 0.000 \\
\texttt{B\_nocode\_rs} & \texttt{R1\_bin} & \texttt{id\_test} & 8.72 & 12,000 & 0.090 & 0.090 & 0.090 & 0.910 & 0.000 & 0.000 \\
\texttt{B\_nocode\_rs} & \texttt{R1\_bin} & \texttt{ood\_scale} & 8.72 & 12,000 & 0.000 & 0.000 & 0.000 & 1.000 & 0.000 & 0.000 \\
\texttt{B\_nocode\_rs} & \texttt{R2\_str} & \texttt{id\_test} & 8.72 & 12,000 & 0.090 & 0.090 & 0.090 & 0.910 & 0.000 & 0.000 \\
\texttt{B\_nocode\_rs} & \texttt{R2\_str} & \texttt{ood\_scale} & 8.72 & 12,000 & 0.000 & 0.000 & 0.000 & 1.000 & 0.000 & 0.000 \\
\texttt{B\_nocode\_rs} & \texttt{C1\_bin} & \texttt{id\_test} & 8.72 & 12,000 & 0.090 & 0.090 & 0.090 & 0.910 & 0.000 & 0.000 \\
\texttt{B\_nocode\_rs} & \texttt{C1\_bin} & \texttt{ood\_scale} & 8.72 & 12,000 & 0.000 & 0.000 & 0.000 & 1.000 & 0.000 & 0.000 \\
\texttt{B\_nocode\_rs} & \texttt{C1\_bin} & \texttt{track2\_real\_rust} & 8.72 & 12,000 & 0.000 & 0.000 & 0.000 & 1.000 & 0.000 & 0.000 \\
\texttt{B\_nocode\_rs} & \texttt{C2\_span} & \texttt{id\_test} & 8.72 & 12,000 & 0.090 & 0.090 & 0.090 & 0.910 & 0.000 & 0.000 \\
\texttt{B\_nocode\_rs} & \texttt{C2\_span} & \texttt{ood\_scale} & 8.72 & 12,000 & 0.000 & 0.000 & 0.000 & 1.000 & 0.000 & 0.000 \\
\texttt{B\_nocode\_rs} & \texttt{C2\_span} & \texttt{track2\_real\_rust} & 8.72 & 12,000 & 0.000 & 0.000 & 0.000 & 1.000 & 0.000 & 0.000 \\
\texttt{B\_nocode\_rs} & \texttt{E\_8M} & \texttt{ood\_permute\_60} & 8.72 & 12,000 & 0.000 & 0.000 & 0.000 & --- & 0.000 & --- \\
\texttt{B\_nocode\_rs} & \texttt{E\_8M} & \texttt{ood\_regime\_shift\_60} & 8.72 & 12,000 & 0.017 & 0.017 & 0.017 & --- & 0.500 & --- \\
\texttt{B\_nocode\_rs} & \texttt{E\_R2} & \texttt{ood\_permute\_60} & 8.72 & 12,000 & 0.000 & 0.000 & 0.000 & --- & 0.000 & --- \\
\texttt{B\_nocode\_rs} & \texttt{E\_R2} & \texttt{ood\_regime\_shift\_60} & 8.72 & 12,000 & 0.017 & 0.017 & 0.017 & --- & 0.500 & --- \\
\texttt{B\_nocode\_rs} & \texttt{E\_C1} & \texttt{ood\_permute\_60} & 8.72 & 12,000 & 0.000 & 0.000 & 0.000 & --- & 0.000 & --- \\
\texttt{B\_nocode\_rs} & \texttt{E\_C1} & \texttt{ood\_regime\_shift\_60} & 8.72 & 12,000 & 0.017 & 0.017 & 0.017 & --- & 0.500 & --- \\
\texttt{B\_nocode\_rs} & \texttt{E\_C2} & \texttt{ood\_permute\_60} & 8.72 & 12,000 & 0.000 & 0.000 & 0.000 & --- & 0.000 & --- \\
\texttt{B\_nocode\_rs} & \texttt{E\_C2} & \texttt{ood\_regime\_shift\_60} & 8.72 & 12,000 & 0.017 & 0.017 & 0.017 & --- & 0.500 & --- \\
\texttt{B\_nocode\_rs\_s2} & \texttt{A} & \texttt{id\_test} & 0.00 & 0 & 0.000 & 0.000 & 0.000 & 1.000 & 0.000 & 0.000 \\
\texttt{B\_nocode\_rs\_s2} & \texttt{A} & \texttt{ood\_scale} & 0.00 & 0 & 0.000 & 0.000 & 0.000 & 1.000 & 0.000 & 0.000 \\
\texttt{B\_nocode\_rs\_s2} & \texttt{A} & \texttt{id\_test} & 4.00 & 5,501 & 0.090 & 0.090 & 0.090 & 0.910 & 0.000 & 0.000 \\
\texttt{B\_nocode\_rs\_s2} & \texttt{A} & \texttt{ood\_scale} & 4.00 & 5,501 & 0.000 & 0.000 & 0.000 & 1.000 & 0.000 & 0.000 \\
\texttt{B\_nocode\_rs\_s2} & \texttt{A} & \texttt{id\_test} & 8.00 & 11,001 & 0.090 & 0.090 & 0.090 & 0.910 & 0.000 & 0.000 \\
\texttt{B\_nocode\_rs\_s2} & \texttt{A} & \texttt{ood\_scale} & 8.00 & 11,001 & 0.000 & 0.000 & 0.000 & 1.000 & 0.000 & 0.000 \\
\end{longtable}

\begin{longtable}{lllrrrrrrrr}
\caption{Complete Stim Worker Metrics ($59$ checkpoint rows).} \label{tab:app_st} \\
\toprule
Run & Stage & Split & Tok(M) & Progs & P@1 & P@4 & P@3rep & Syn & RVR & Sem \\
\midrule
\endfirsthead
\toprule
Run & Stage & Split & Tok(M) & Progs & P@1 & P@4 & P@3rep & Syn & RVR & Sem \\
\midrule
\endhead
\bottomrule
\endfoot
\texttt{B\_nocode\_st} & \texttt{A} & \texttt{id\_test} & 0.00 & 0 & 0.000 & 0.000 & 0.000 & 1.000 & 0.000 & 0.000 \\
\texttt{B\_nocode\_st} & \texttt{A} & \texttt{ood\_scale} & 0.00 & 0 & 0.000 & 0.000 & 0.000 & 1.000 & 0.000 & 0.000 \\
\texttt{B\_nocode\_st} & \texttt{A} & \texttt{id\_test} & 1.00 & 5,421 & 0.970 & 0.970 & 0.970 & 0.000 & 0.020 & 0.010 \\
\texttt{B\_nocode\_st} & \texttt{A} & \texttt{ood\_scale} & 1.00 & 5,421 & 0.117 & 0.117 & 0.117 & 0.083 & 0.650 & 0.150 \\
\texttt{B\_nocode\_st} & \texttt{A (12k)} & \texttt{id\_test} & 2.22 & 12,000 & 0.960 & 0.990 & 0.960 & 0.000 & 0.030 & 0.010 \\
\texttt{B\_nocode\_st} & \texttt{A (12k)} & \texttt{ood\_scale} & 2.22 & 12,000 & 0.200 & 0.200 & 0.200 & 0.000 & 0.683 & 0.117 \\
\texttt{B\_nocode\_st} & \texttt{A} & \texttt{id\_test} & 3.00 & 16,256 & 0.980 & 0.980 & 0.980 & 0.010 & 0.010 & 0.000 \\
\texttt{B\_nocode\_st} & \texttt{A} & \texttt{ood\_scale} & 3.00 & 16,256 & 0.150 & 0.150 & 0.150 & 0.000 & 0.633 & 0.217 \\
\texttt{B\_nocode\_st} & \texttt{A} & \texttt{id\_test} & 6.00 & 32,497 & 1.000 & 1.000 & 1.000 & 0.000 & 0.000 & 0.000 \\
\texttt{B\_nocode\_st} & \texttt{A} & \texttt{ood\_scale} & 6.00 & 32,497 & 0.317 & 0.317 & 0.317 & 0.000 & 0.567 & 0.117 \\
\texttt{B\_nocode\_st} & \texttt{A} & \texttt{id\_test} & 8.00 & 43,306 & 1.000 & 1.000 & 1.000 & 0.000 & 0.000 & 0.000 \\
\texttt{B\_nocode\_st} & \texttt{A} & \texttt{ood\_scale} & 8.00 & 43,306 & 0.317 & 0.317 & 0.317 & 0.000 & 0.617 & 0.067 \\
\texttt{B\_nocode\_st} & \texttt{A} & \texttt{track2\_qec\_d5} & 8.00 & 43,306 & 0.000 & 0.000 & 0.000 & 0.750 & 0.250 & 0.000 \\
\texttt{B\_code\_st} & \texttt{A} & \texttt{id\_test} & 0.00 & 0 & 0.000 & 0.000 & 0.000 & 1.000 & 0.000 & 0.000 \\
\texttt{B\_code\_st} & \texttt{A} & \texttt{ood\_scale} & 0.00 & 0 & 0.000 & 0.000 & 0.000 & 1.000 & 0.000 & 0.000 \\
\texttt{B\_code\_st} & \texttt{A} & \texttt{id\_test} & 1.00 & 5,421 & 0.960 & 0.970 & 0.960 & 0.000 & 0.040 & 0.000 \\
\texttt{B\_code\_st} & \texttt{A} & \texttt{ood\_scale} & 1.00 & 5,421 & 0.183 & 0.183 & 0.183 & 0.017 & 0.683 & 0.117 \\
\texttt{B\_code\_st} & \texttt{A} & \texttt{id\_test} & 3.00 & 16,256 & 1.000 & 1.000 & 1.000 & 0.000 & 0.000 & 0.000 \\
\texttt{B\_code\_st} & \texttt{A} & \texttt{ood\_scale} & 3.00 & 16,256 & 0.350 & 0.350 & 0.350 & 0.000 & 0.400 & 0.250 \\
\texttt{B\_code\_st} & \texttt{A} & \texttt{id\_test} & 6.00 & 32,497 & 1.000 & 1.000 & 1.000 & 0.000 & 0.000 & 0.000 \\
\texttt{B\_code\_st} & \texttt{A} & \texttt{ood\_scale} & 6.00 & 32,497 & 0.367 & 0.367 & 0.367 & 0.000 & 0.350 & 0.283 \\
\texttt{B\_code\_st} & \texttt{A} & \texttt{id\_test} & 8.00 & 43,306 & 1.000 & 1.000 & 1.000 & 0.000 & 0.000 & 0.000 \\
\texttt{B\_code\_st} & \texttt{A} & \texttt{ood\_scale} & 8.00 & 43,306 & 0.367 & 0.367 & 0.367 & 0.000 & 0.350 & 0.283 \\
\texttt{B\_code\_st} & \texttt{A} & \texttt{track2\_qec\_d5} & 8.00 & 43,306 & 0.000 & 0.000 & 0.000 & 0.750 & 0.000 & 0.250 \\
\texttt{B\_nomath\_st} & \texttt{A} & \texttt{id\_test} & 0.00 & 0 & 0.000 & 0.000 & 0.000 & 1.000 & 0.000 & 0.000 \\
\texttt{B\_nomath\_st} & \texttt{A} & \texttt{ood\_scale} & 0.00 & 0 & 0.000 & 0.000 & 0.000 & 1.000 & 0.000 & 0.000 \\
\texttt{B\_nomath\_st} & \texttt{A} & \texttt{id\_test} & 1.00 & 5,421 & 0.970 & 0.970 & 0.970 & 0.000 & 0.030 & 0.000 \\
\texttt{B\_nomath\_st} & \texttt{A} & \texttt{ood\_scale} & 1.00 & 5,421 & 0.100 & 0.100 & 0.100 & 0.050 & 0.733 & 0.117 \\
\texttt{B\_nomath\_st} & \texttt{A} & \texttt{id\_test} & 3.00 & 16,256 & 0.990 & 0.990 & 0.990 & 0.000 & 0.000 & 0.010 \\
\texttt{B\_nomath\_st} & \texttt{A} & \texttt{ood\_scale} & 3.00 & 16,256 & 0.167 & 0.167 & 0.167 & 0.017 & 0.717 & 0.100 \\
\texttt{B\_nomath\_st} & \texttt{A} & \texttt{id\_test} & 6.00 & 32,497 & 1.000 & 1.000 & 1.000 & 0.000 & 0.000 & 0.000 \\
\texttt{B\_nomath\_st} & \texttt{A} & \texttt{ood\_scale} & 6.00 & 32,497 & 0.267 & 0.267 & 0.267 & 0.000 & 0.483 & 0.250 \\
\texttt{B\_nomath\_st} & \texttt{A} & \texttt{id\_test} & 8.00 & 43,306 & 1.000 & 1.000 & 1.000 & 0.000 & 0.000 & 0.000 \\
\texttt{B\_nomath\_st} & \texttt{A} & \texttt{ood\_scale} & 8.00 & 43,306 & 0.300 & 0.300 & 0.300 & 0.000 & 0.467 & 0.233 \\
\texttt{B\_nomath\_st} & \texttt{A} & \texttt{track2\_qec\_d5} & 8.00 & 43,306 & 0.000 & 0.000 & 0.000 & 0.750 & 0.250 & 0.000 \\
\texttt{B\_nocode\_st} & \texttt{R1\_bin} & \texttt{id\_test} & 8.00 & 43,306 & 1.000 & 1.000 & 1.000 & 0.000 & 0.000 & 0.000 \\
\texttt{B\_nocode\_st} & \texttt{R1\_bin} & \texttt{ood\_scale} & 8.00 & 43,306 & 0.317 & 0.317 & 0.317 & 0.000 & 0.617 & 0.067 \\
\texttt{B\_nocode\_st} & \texttt{R2\_str} & \texttt{id\_test} & 8.00 & 43,306 & 1.000 & 1.000 & 1.000 & 0.000 & 0.000 & 0.000 \\
\texttt{B\_nocode\_st} & \texttt{R2\_str} & \texttt{ood\_scale} & 8.00 & 43,306 & 0.317 & 0.317 & 0.317 & 0.000 & 0.617 & 0.067 \\
\texttt{B\_nocode\_st} & \texttt{C1\_bin} & \texttt{id\_test} & 8.00 & 43,306 & 1.000 & 1.000 & 1.000 & 0.000 & 0.000 & 0.000 \\
\texttt{B\_nocode\_st} & \texttt{C1\_bin} & \texttt{ood\_scale} & 8.00 & 43,306 & 0.317 & 0.317 & 0.317 & 0.000 & 0.467 & 0.217 \\
\texttt{B\_nocode\_st} & \texttt{C1\_bin} & \texttt{track2\_qec\_d5} & 8.00 & 43,306 & 0.000 & 0.000 & 0.000 & 0.750 & 0.250 & 0.000 \\
\texttt{B\_nocode\_st} & \texttt{C2\_span} & \texttt{id\_test} & 8.00 & 43,306 & 1.000 & 1.000 & 1.000 & 0.000 & 0.000 & 0.000 \\
\texttt{B\_nocode\_st} & \texttt{C2\_span} & \texttt{ood\_scale} & 8.00 & 43,306 & 0.317 & 0.317 & 0.317 & 0.000 & 0.433 & 0.250 \\
\texttt{B\_nocode\_st} & \texttt{C2\_span} & \texttt{track2\_qec\_d5} & 8.00 & 43,306 & 0.000 & 0.000 & 0.000 & 0.750 & 0.250 & 0.000 \\
\texttt{B\_nocode\_st} & \texttt{E\_8M} & \texttt{ood\_permute\_60} & 8.00 & 43,306 & 0.417 & 0.417 & 0.417 & --- & 0.500 & --- \\
\texttt{B\_nocode\_st} & \texttt{E\_8M} & \texttt{ood\_regime\_shift\_60} & 8.00 & 43,306 & 0.000 & 0.000 & 0.000 & --- & 0.267 & --- \\
\texttt{B\_nocode\_st} & \texttt{E\_R2} & \texttt{ood\_permute\_60} & 8.00 & 43,306 & 0.417 & 0.417 & 0.417 & --- & 0.500 & --- \\
\texttt{B\_nocode\_st} & \texttt{E\_R2} & \texttt{ood\_regime\_shift\_60} & 8.00 & 43,306 & 0.000 & 0.000 & 0.000 & --- & 0.267 & --- \\
\texttt{B\_nocode\_st} & \texttt{E\_C1} & \texttt{ood\_permute\_60} & 8.00 & 43,306 & 0.450 & 0.450 & 0.450 & --- & 0.400 & --- \\
\texttt{B\_nocode\_st} & \texttt{E\_C1} & \texttt{ood\_regime\_shift\_60} & 8.00 & 43,306 & 0.000 & 0.000 & 0.000 & --- & 0.167 & --- \\
\texttt{B\_nocode\_st} & \texttt{E\_C2} & \texttt{ood\_permute\_60} & 8.00 & 43,306 & 0.433 & 0.433 & 0.433 & --- & 0.433 & --- \\
\texttt{B\_nocode\_st} & \texttt{E\_C2} & \texttt{ood\_regime\_shift\_60} & 8.00 & 43,306 & 0.000 & 0.000 & 0.000 & --- & 0.167 & --- \\
\texttt{B\_nocode\_st\_s2} & \texttt{A} & \texttt{id\_test} & 0.00 & 0 & 0.000 & 0.000 & 0.000 & 1.000 & 0.000 & 0.000 \\
\texttt{B\_nocode\_st\_s2} & \texttt{A} & \texttt{ood\_scale} & 0.00 & 0 & 0.000 & 0.000 & 0.000 & 1.000 & 0.000 & 0.000 \\
\texttt{B\_nocode\_st\_s2} & \texttt{A} & \texttt{id\_test} & 4.00 & 21,669 & 1.000 & 1.000 & 1.000 & 0.000 & 0.000 & 0.000 \\
\texttt{B\_nocode\_st\_s2} & \texttt{A} & \texttt{ood\_scale} & 4.00 & 21,669 & 0.333 & 0.333 & 0.333 & 0.000 & 0.500 & 0.167 \\
\texttt{B\_nocode\_st\_s2} & \texttt{A} & \texttt{id\_test} & 8.00 & 43,306 & 1.000 & 1.000 & 1.000 & 0.000 & 0.000 & 0.000 \\
\texttt{B\_nocode\_st\_s2} & \texttt{A} & \texttt{ood\_scale} & 8.00 & 43,306 & 0.350 & 0.350 & 0.350 & 0.000 & 0.417 & 0.233 \\
\end{longtable}
}

\section{Stage D Layer-Wise Linear Probes \& Stage C GRPO Logs}
Table~\ref{tab:app_probes} lists all $25$ individual layer-wise probe evaluations across the five models, and Table~\ref{tab:app_grpo} lists per-iteration Stim GRPO trajectories.

{\scriptsize
\begin{longtable}{llrrrrr}
\caption{Full Stage D Residual-Stream Linear Probe Metrics ($25$ layer evaluations).} \label{tab:app_probes} \\
\toprule
Model & Layer ($\lambda$) & Macro-F1 & Exact Match & $d_{1\text{--}4}$ F1 & $d_{5\text{--}8}$ F1 & $d_{9\text{--}14}$ F1 \\
\midrule
\endfirsthead
\toprule
Model & Layer ($\lambda$) & Macro-F1 & Exact Match & $d_{1\text{--}4}$ F1 & $d_{5\text{--}8}$ F1 & $d_{9\text{--}14}$ F1 \\
\midrule
\endhead
\bottomrule
\endfoot
\texttt{B\_nocode\_py\_8M} & \texttt{L0} ($\lambda=0.01$) & 0.9900 & 0.9373 & 0.9894 & 0.9922 & 0.9897 \\
\texttt{B\_nocode\_py\_8M} & \texttt{L4} ($\lambda=1$) & 0.9884 & 0.9221 & 0.9842 & 0.9945 & 0.9879 \\
\texttt{B\_nocode\_py\_8M} & \texttt{L8} ($\lambda=1$) & 0.9767 & 0.8450 & 0.9833 & 0.9910 & 0.9738 \\
\texttt{B\_nocode\_py\_8M} & \texttt{L12} ($\lambda=1$) & 0.9737 & 0.8226 & 0.9778 & 0.9887 & 0.9709 \\
\texttt{B\_nocode\_py\_8M} & \texttt{L15} ($\lambda=1$) & 0.9690 & 0.7927 & 0.9808 & 0.9866 & 0.9650 \\
\midrule
\texttt{B\_nocode\_rs\_8M} & \texttt{L0} ($\lambda=100$) & 0.7977 & 0.6865 & 0.9287 & 0.9761 & 0.7158 \\
\texttt{B\_nocode\_rs\_8M} & \texttt{L4} ($\lambda=100$) & 0.7963 & 0.6830 & 0.9503 & 0.9880 & 0.7084 \\
\texttt{B\_nocode\_rs\_8M} & \texttt{L8} ($\lambda=100$) & 0.8078 & 0.6816 & 0.9517 & 0.9844 & 0.7213 \\
\texttt{B\_nocode\_rs\_8M} & \texttt{L12} ($\lambda=100$) & 0.8093 & 0.6795 & 0.9484 & 0.9771 & 0.7242 \\
\texttt{B\_nocode\_rs\_8M} & \texttt{L15} ($\lambda=100$) & 0.8172 & 0.6749 & 0.9435 & 0.9786 & 0.7334 \\
\midrule
\texttt{C2\_GRPO\_rs} & \texttt{L0} ($\lambda=1$) & 0.8014 & 0.7463 & 0.9542 & 0.9793 & 0.7173 \\
\texttt{C2\_GRPO\_rs} & \texttt{L4} ($\lambda=1$) & 0.7903 & 0.7175 & 0.9778 & 0.9988 & 0.6983 \\
\texttt{C2\_GRPO\_rs} & \texttt{L8} ($\lambda=100$) & 0.8042 & 0.6837 & 0.9517 & 0.9844 & 0.7169 \\
\texttt{C2\_GRPO\_rs} & \texttt{L12} ($\lambda=100$) & 0.8111 & 0.6854 & 0.9480 & 0.9771 & 0.7258 \\
\texttt{C2\_GRPO\_rs} & \texttt{L15} ($\lambda=100$) & 0.8012 & 0.6598 & 0.9443 & 0.9786 & 0.7147 \\
\midrule
\texttt{B\_nocode\_st\_8M} & \texttt{L0} ($\lambda=1$) & 0.9619 & 0.9212 & 0.9550 & 0.9401 & 0.9654 \\
\texttt{B\_nocode\_st\_8M} & \texttt{L4} ($\lambda=0.01$) & 0.9773 & 0.9540 & 0.9943 & 0.9915 & 0.9729 \\
\texttt{B\_nocode\_st\_8M} & \texttt{L8} ($\lambda=0.01$) & 0.9874 & 0.9746 & 1.0000 & 1.0000 & 0.9839 \\
\texttt{B\_nocode\_st\_8M} & \texttt{L12} ($\lambda=0.01$) & 0.9890 & 0.9770 & 1.0000 & 1.0000 & 0.9860 \\
\texttt{B\_nocode\_st\_8M} & \texttt{L15} ($\lambda=1$) & 0.9883 & 0.9759 & 1.0000 & 1.0000 & 0.9850 \\
\midrule
\texttt{C2\_GRPO\_st} & \texttt{L0} ($\lambda=1$) & 0.9620 & 0.9215 & 0.9564 & 0.9467 & 0.9646 \\
\texttt{C2\_GRPO\_st} & \texttt{L4} ($\lambda=0.01$) & 0.9770 & 0.9535 & 0.9932 & 0.9891 & 0.9731 \\
\texttt{C2\_GRPO\_st} & \texttt{L8} ($\lambda=0.01$) & 0.9868 & 0.9733 & 1.0000 & 1.0000 & 0.9831 \\
\texttt{C2\_GRPO\_st} & \texttt{L12} ($\lambda=0.01$) & 0.9902 & 0.9796 & 1.0000 & 1.0000 & 0.9875 \\
\texttt{C2\_GRPO\_st} & \texttt{L15} ($\lambda=0.01$) & 0.9881 & 0.9757 & 1.0000 & 1.0000 & 0.9849 \\
\end{longtable}
}

\begin{table}[ht]
\centering
\caption{Stage C Stim GRPO Per-Iteration Trajectories ($G=4$, $128$ rollouts/iter, peak HBM $4.95$--$5.21\,\mathrm{GB}$).}
\label{tab:app_grpo}
\scriptsize
\begin{tabular}{rrrrrr}
\toprule
Iter & \texttt{C1} Rew & \texttt{C2} Rew & Pass Rate & Rollout RVR & \texttt{C2} Loss \\
\midrule
1 & 0.9688 & 0.9734 & 0.9688 & 0.0312 & 0.00010 \\
2 & 0.8750 & 0.8750 & 0.8750 & 0.0000 & 0.00025 \\
3 & 0.9062 & 0.9109 & 0.9062 & 0.0312 & 0.00015 \\
4 & 0.8594 & 0.8922 & 0.8594 & 0.0312 & 0.03640 \\
5 & 0.9062 & 0.9062 & 0.9062 & 0.0000 & 0.00010 \\
6 & 0.9688 & 0.9688 & 0.9688 & 0.0000 & 0.00011 \\
7 & 1.0000 & 1.0000 & 1.0000 & 0.0000 & 0.00009 \\
8 & 0.9062 & 0.9145 & 0.9062 & 0.0547 & 0.00009 \\
9 & 0.9375 & 0.9516 & 0.9375 & 0.0000 & 0.00012 \\
10 & 0.8125 & 0.8359 & 0.8125 & 0.0625 & 0.00009 \\
\bottomrule
\end{tabular}
\end{table}

\section{Complete Same-Syntax Rattle \& Unconfounded Rust Metrics}
\label{app:rattle_metrics}
Table~\ref{tab:app_rattle} lists all $52$ checkpoint evaluations from \texttt{results\_checkpoints\_rattle.jsonl} ($1{,}536/2{,}048$ decode caps, \texttt{us-west4-a} On-Demand \texttt{TPU~v5e}, JAX~0.6.2, Flax~0.10.7, real Stage~3 \texttt{rattle} + \texttt{antt}). Nominal \texttt{Tok(M)=8.00} on \texttt{B\_nocode\_rt\_con} \texttt{C2\_GRPO} reflects resumption from the terminal \texttt{matched\_10k\_programs} checkpoint ($8.34\mathrm{M}$ code tokens, $10{,}000$ programs). Table~\ref{tab:app_rattle_probes} reports all $20$ Rattle layer-wise Stage~D probe evaluations.

{\scriptsize
\renewcommand{\arraystretch}{0.86}
\setlength{\tabcolsep}{2.3pt}
\begin{longtable}{lllrrrrrrrrrr}
\caption{Complete Rattle Ladder and Unconfounded Rust Worker Metrics ($52$ checkpoint rows).} \label{tab:app_rattle} \\
\toprule
Run & Stage & Split & Tok & Progs & P@1 & P@4 & Syn & RVR & Con & Sem & VL & Ver(s) \\
\midrule
\endfirsthead
\toprule
Run & Stage & Split & Tok & Progs & P@1 & P@4 & Syn & RVR & Con & Sem & VL & Ver(s) \\
\midrule
\endhead
\bottomrule
\endfoot
\texttt{B\_nocode\_rs\_loss} & \texttt{A} & \texttt{id\_test} & 0.00 & 0 & 0.000 & 0.000 & 1.000 & 0.000 & 0.000 & 0.000 & 0.5865 & 0.055 \\
\texttt{B\_nocode\_rs\_loss} & \texttt{A} & \texttt{ood\_scale} & 0.00 & 0 & 0.000 & 0.000 & 1.000 & 0.000 & 0.000 & 0.000 & 0.6229 & 0.034 \\
\texttt{B\_nocode\_rs\_loss} & \texttt{A} & \texttt{id\_test} & 1.00 & 1,381 & 0.570 & 0.570 & 0.090 & 0.020 & 0.000 & 0.320 & 0.0030 & 0.328 \\
\texttt{B\_nocode\_rs\_loss} & \texttt{A} & \texttt{ood\_scale} & 1.00 & 1,381 & 0.000 & 0.000 & 0.700 & 0.000 & 0.000 & 0.300 & 0.2982 & 0.088 \\
\texttt{B\_nocode\_rs\_loss} & \texttt{A} & \texttt{id\_test} & 3.00 & 4,136 & 0.960 & 0.960 & 0.000 & 0.000 & 0.000 & 0.040 & -0.0001 & 0.237 \\
\texttt{B\_nocode\_rs\_loss} & \texttt{A} & \texttt{ood\_scale} & 3.00 & 4,136 & 0.000 & 0.000 & 0.650 & 0.000 & 0.000 & 0.350 & 0.2302 & 0.081 \\
\texttt{B\_nocode\_rs\_loss} & \texttt{A} & \texttt{id\_test} & 6.00 & 8,260 & 1.000 & 1.000 & 0.000 & 0.000 & 0.000 & 0.000 & -0.0002 & 0.229 \\
\texttt{B\_nocode\_rs\_loss} & \texttt{A} & \texttt{ood\_scale} & 6.00 & 8,260 & 0.017 & 0.017 & 0.683 & 0.000 & 0.000 & 0.300 & 0.2103 & 0.080 \\
\texttt{B\_nocode\_rs\_loss} & \texttt{A (10k)} & \texttt{id\_test} & 7.28 & 10,000 & 1.000 & 1.000 & 0.000 & 0.000 & 0.000 & 0.000 & --- & 0.235 \\
\texttt{B\_nocode\_rs\_loss} & \texttt{A (10k)} & \texttt{ood\_scale} & 7.28 & 10,000 & 0.033 & 0.033 & 0.683 & 0.017 & 0.000 & 0.267 & --- & 0.078 \\
\texttt{B\_nocode\_rs\_loss} & \texttt{A} & \texttt{id\_test} & 8.00 & 11,000 & 1.000 & 1.000 & 0.000 & 0.000 & 0.000 & 0.000 & -0.0001 & 0.224 \\
\texttt{B\_nocode\_rs\_loss} & \texttt{A} & \texttt{ood\_scale} & 8.00 & 11,000 & 0.033 & 0.033 & 0.750 & 0.017 & 0.000 & 0.200 & 0.2070 & 0.067 \\
\midrule
\texttt{B\_nocode\_rt\_aff} & \texttt{A} & \texttt{id\_test} & 0.00 & 0 & 0.000 & 0.000 & 1.000 & 0.000 & 0.000 & 0.000 & 0.5793 & 0.045 \\
\texttt{B\_nocode\_rt\_aff} & \texttt{A} & \texttt{ood\_scale} & 0.00 & 0 & 0.000 & 0.000 & 1.000 & 0.000 & 0.000 & 0.000 & 0.6416 & 0.031 \\
\texttt{B\_nocode\_rt\_aff} & \texttt{A} & \texttt{id\_test} & 1.00 & 1,351 & 0.450 & 0.450 & 0.120 & 0.030 & 0.000 & 0.400 & 0.0036 & 0.118 \\
\texttt{B\_nocode\_rt\_aff} & \texttt{A} & \texttt{ood\_scale} & 1.00 & 1,351 & 0.000 & 0.000 & 0.817 & 0.083 & 0.000 & 0.100 & 0.2745 & 0.023 \\
\texttt{B\_nocode\_rt\_aff} & \texttt{A} & \texttt{id\_test} & 3.00 & 4,052 & 0.980 & 0.980 & 0.000 & 0.000 & 0.000 & 0.020 & -0.0004 & 0.135 \\
\texttt{B\_nocode\_rt\_aff} & \texttt{A} & \texttt{ood\_scale} & 3.00 & 4,052 & 0.033 & 0.033 & 0.867 & 0.017 & 0.000 & 0.083 & 0.2430 & 0.028 \\
\texttt{B\_nocode\_rt\_aff} & \texttt{A} & \texttt{id\_test} & 6.00 & 8,082 & 1.000 & 1.000 & 0.000 & 0.000 & 0.000 & 0.000 & -0.0002 & 0.141 \\
\texttt{B\_nocode\_rt\_aff} & \texttt{A} & \texttt{ood\_scale} & 6.00 & 8,082 & 0.033 & 0.033 & 0.767 & 0.000 & 0.000 & 0.200 & 0.2112 & 0.031 \\
\texttt{B\_nocode\_rt\_aff} & \texttt{A (10k)} & \texttt{id\_test} & 7.43 & 10,000 & 1.000 & 1.000 & 0.000 & 0.000 & 0.000 & 0.000 & --- & 0.142 \\
\texttt{B\_nocode\_rt\_aff} & \texttt{A (10k)} & \texttt{ood\_scale} & 7.43 & 10,000 & 0.050 & 0.050 & 0.767 & 0.000 & 0.000 & 0.183 & --- & 0.037 \\
\texttt{B\_nocode\_rt\_aff} & \texttt{A} & \texttt{id\_test} & 8.00 & 10,772 & 1.000 & 1.000 & 0.000 & 0.000 & 0.000 & 0.000 & -0.0005 & 0.149 \\
\texttt{B\_nocode\_rt\_aff} & \texttt{A} & \texttt{ood\_scale} & 8.00 & 10,772 & 0.083 & 0.083 & 0.767 & 0.000 & 0.000 & 0.150 & 0.2040 & 0.038 \\
\midrule
\texttt{B\_nocode\_rt\_lin} & \texttt{A} & \texttt{id\_test} & 0.00 & 0 & 0.000 & 0.000 & 1.000 & 0.000 & 0.000 & 0.000 & 0.5999 & 0.035 \\
\texttt{B\_nocode\_rt\_lin} & \texttt{A} & \texttt{ood\_scale} & 0.00 & 0 & 0.000 & 0.000 & 1.000 & 0.000 & 0.000 & 0.000 & 0.7043 & 0.023 \\
\texttt{B\_nocode\_rt\_lin} & \texttt{A} & \texttt{id\_test} & 1.00 & 1,329 & 0.560 & 0.560 & 0.280 & 0.010 & 0.000 & 0.150 & 0.0045 & 0.088 \\
\texttt{B\_nocode\_rt\_lin} & \texttt{A} & \texttt{ood\_scale} & 1.00 & 1,329 & 0.000 & 0.000 & 0.883 & 0.017 & 0.000 & 0.100 & 0.3645 & 0.026 \\
\texttt{B\_nocode\_rt\_lin} & \texttt{A} & \texttt{id\_test} & 3.00 & 3,977 & 0.920 & 0.920 & 0.000 & 0.000 & 0.000 & 0.080 & 0.0004 & 0.133 \\
\texttt{B\_nocode\_rt\_lin} & \texttt{A} & \texttt{ood\_scale} & 3.00 & 3,977 & 0.000 & 0.000 & 0.650 & 0.083 & 0.000 & 0.267 & 0.2990 & 0.031 \\
\texttt{B\_nocode\_rt\_lin} & \texttt{A} & \texttt{id\_test} & 6.00 & 7,925 & 1.000 & 1.000 & 0.000 & 0.000 & 0.000 & 0.000 & -0.0001 & 0.135 \\
\texttt{B\_nocode\_rt\_lin} & \texttt{A} & \texttt{ood\_scale} & 6.00 & 7,925 & 0.033 & 0.033 & 0.800 & 0.000 & 0.000 & 0.167 & 0.2823 & 0.032 \\
\texttt{B\_nocode\_rt\_lin} & \texttt{A (10k)} & \texttt{id\_test} & 7.57 & 10,000 & 1.000 & 1.000 & 0.000 & 0.000 & 0.000 & 0.000 & --- & 0.141 \\
\texttt{B\_nocode\_rt\_lin} & \texttt{A (10k)} & \texttt{ood\_scale} & 7.57 & 10,000 & 0.033 & 0.033 & 0.817 & 0.000 & 0.000 & 0.150 & --- & 0.031 \\
\texttt{B\_nocode\_rt\_lin} & \texttt{A} & \texttt{id\_test} & 8.00 & 10,574 & 1.000 & 1.000 & 0.000 & 0.000 & 0.000 & 0.000 & 0.0000 & 0.144 \\
\texttt{B\_nocode\_rt\_lin} & \texttt{A} & \texttt{ood\_scale} & 8.00 & 10,574 & 0.033 & 0.033 & 0.833 & 0.000 & 0.000 & 0.133 & 0.2794 & 0.030 \\
\texttt{B\_nocode\_rt\_lin} & \texttt{C2\_GRPO} & \texttt{id\_test} & 8.00 & 10,575 & 1.000 & 1.000 & 0.000 & 0.000 & 0.000 & 0.000 & --- & 0.134 \\
\texttt{B\_nocode\_rt\_lin} & \texttt{C2\_GRPO} & \texttt{ood\_scale} & 8.00 & 10,575 & 0.033 & 0.033 & 0.833 & 0.000 & 0.000 & 0.133 & --- & 0.030 \\
\midrule
\texttt{B\_nocode\_rt\_con} & \texttt{A} & \texttt{id\_test} & 0.00 & 0 & 0.000 & 0.000 & 0.060 & 0.000 & 0.940 & 0.000 & 0.6136 & 0.033 \\
\texttt{B\_nocode\_rt\_con} & \texttt{A} & \texttt{ood\_scale} & 0.00 & 0 & 0.000 & 0.000 & 0.233 & 0.000 & 0.767 & 0.000 & 0.7667 & 0.023 \\
\texttt{B\_nocode\_rt\_con} & \texttt{A} & \texttt{id\_test} & 1.00 & 1,208 & 0.680 & 0.680 & 0.000 & 0.040 & 0.000 & 0.280 & 0.0021 & 3.891 \\
\texttt{B\_nocode\_rt\_con} & \texttt{A} & \texttt{ood\_scale} & 1.00 & 1,208 & 0.000 & 0.000 & 0.350 & 0.600 & 0.000 & 0.050 & 0.4195 & 0.159 \\
\texttt{B\_nocode\_rt\_con} & \texttt{A} & \texttt{id\_test} & 3.00 & 3,613 & 0.920 & 0.920 & 0.000 & 0.000 & 0.000 & 0.080 & -0.0001 & 2.689 \\
\texttt{B\_nocode\_rt\_con} & \texttt{A} & \texttt{ood\_scale} & 3.00 & 3,613 & 0.000 & 0.000 & 0.850 & 0.133 & 0.000 & 0.017 & 0.3334 & 0.064 \\
\texttt{B\_nocode\_rt\_con} & \texttt{A} & \texttt{id\_test} & 6.00 & 7,202 & 1.000 & 1.000 & 0.000 & 0.000 & 0.000 & 0.000 & -0.0003 & 2.685 \\
\texttt{B\_nocode\_rt\_con} & \texttt{A} & \texttt{ood\_scale} & 6.00 & 7,202 & 0.033 & 0.033 & 0.817 & 0.067 & 0.000 & 0.083 & 0.3117 & 0.357 \\
\texttt{B\_nocode\_rt\_con} & \texttt{A} & \texttt{id\_test} & 8.00 & 9,606 & 1.000 & 1.000 & 0.000 & 0.000 & 0.000 & 0.000 & -0.0004 & 2.695 \\
\texttt{B\_nocode\_rt\_con} & \texttt{A} & \texttt{ood\_scale} & 8.00 & 9,606 & 0.033 & 0.033 & 0.867 & 0.017 & 0.000 & 0.083 & 0.2963 & 0.358 \\
\texttt{B\_nocode\_rt\_con} & \texttt{A (10k)} & \texttt{id\_test} & 8.34 & 10,000 & 1.000 & 1.000 & 0.000 & 0.000 & 0.000 & 0.000 & --- & 2.688 \\
\texttt{B\_nocode\_rt\_con} & \texttt{A (10k)} & \texttt{ood\_scale} & 8.34 & 10,000 & 0.033 & 0.033 & 0.867 & 0.017 & 0.000 & 0.083 & --- & 0.357 \\
\texttt{B\_nocode\_rt\_con} & \texttt{C2\_GRPO} & \texttt{id\_test} & 8.00 & 10,000 & 1.000 & 1.000 & 0.000 & 0.000 & 0.000 & 0.000 & --- & 2.702 \\
\texttt{B\_nocode\_rt\_con} & \texttt{C2\_GRPO} & \texttt{ood\_scale} & 8.00 & 10,000 & 0.033 & 0.033 & 0.867 & 0.017 & 0.000 & 0.083 & --- & 0.356 \\
\end{longtable}

\begin{longtable}{llrrrrr}
\caption{Rattle Stage D Residual-Stream Linear Probe Metrics ($20$ layer evaluations).} \label{tab:app_rattle_probes} \\
\toprule
Model & Layer ($\lambda$) & Macro-F1 & Exact Match & $d_{1\text{--}4}$ F1 & $d_{5\text{--}8}$ F1 & $d_{9\text{--}14}$ F1 \\
\midrule
\endfirsthead
\toprule
Model & Layer ($\lambda$) & Macro-F1 & Exact Match & $d_{1\text{--}4}$ F1 & $d_{5\text{--}8}$ F1 & $d_{9\text{--}14}$ F1 \\
\midrule
\endhead
\bottomrule
\endfoot
\texttt{B\_nocode\_rt\_aff} & \texttt{L0} ($\lambda=0.01$) & 0.9255 & 0.8808 & 0.9669 & 0.9815 & 0.8942 \\
\texttt{B\_nocode\_rt\_aff} & \texttt{L4} ($\lambda=1$) & 0.9225 & 0.8359 & 0.9816 & 0.9960 & 0.8820 \\
\texttt{B\_nocode\_rt\_aff} & \texttt{L8} ($\lambda=1$) & 0.9147 & 0.8060 & 0.9700 & 0.9830 & 0.8757 \\
\texttt{B\_nocode\_rt\_aff} & \texttt{L12} ($\lambda=1$) & 0.9085 & 0.7915 & 0.9618 & 0.9799 & 0.8695 \\
\texttt{B\_nocode\_rt\_aff} & \texttt{L15} ($\lambda=1$) & 0.9112 & 0.7915 & 0.9576 & 0.9799 & 0.8739 \\
\midrule
\texttt{B\_nocode\_rt\_lin} & \texttt{L0} ($\lambda=0.01$) & 0.9701 & 0.9500 & 0.9977 & 1.0000 & 0.9619 \\
\texttt{B\_nocode\_rt\_lin} & \texttt{L4} ($\lambda=1$) & 0.9705 & 0.9472 & 1.0000 & 1.0000 & 0.9621 \\
\texttt{B\_nocode\_rt\_lin} & \texttt{L8} ($\lambda=0.01$) & 0.9722 & 0.9507 & 1.0000 & 1.0000 & 0.9642 \\
\texttt{B\_nocode\_rt\_lin} & \texttt{L12} ($\lambda=100$) & 0.9663 & 0.9385 & 0.9985 & 1.0000 & 0.9567 \\
\texttt{B\_nocode\_rt\_lin} & \texttt{L15} ($\lambda=100$) & 0.9701 & 0.9441 & 1.0000 & 1.0000 & 0.9615 \\
\midrule
\texttt{B\_nocode\_rt\_lin\_C2\_GRPO} & \texttt{L0} ($\lambda=0.01$) & 0.9701 & 0.9500 & 0.9977 & 1.0000 & 0.9619 \\
\texttt{B\_nocode\_rt\_lin\_C2\_GRPO} & \texttt{L4} ($\lambda=1$) & 0.9705 & 0.9472 & 1.0000 & 1.0000 & 0.9621 \\
\texttt{B\_nocode\_rt\_lin\_C2\_GRPO} & \texttt{L8} ($\lambda=0.01$) & 0.9722 & 0.9507 & 1.0000 & 1.0000 & 0.9642 \\
\texttt{B\_nocode\_rt\_lin\_C2\_GRPO} & \texttt{L12} ($\lambda=100$) & 0.9663 & 0.9385 & 0.9985 & 1.0000 & 0.9567 \\
\texttt{B\_nocode\_rt\_lin\_C2\_GRPO} & \texttt{L15} ($\lambda=100$) & 0.9701 & 0.9441 & 1.0000 & 1.0000 & 0.9615 \\
\midrule
\texttt{B\_nocode\_rt\_con} & \texttt{L0} ($\lambda=0.01$) & 0.9627 & 0.9467 & 0.9985 & 1.0000 & 0.9521 \\
\texttt{B\_nocode\_rt\_con} & \texttt{L4} ($\lambda=1$) & 0.9699 & 0.9478 & 1.0000 & 1.0000 & 0.9612 \\
\texttt{B\_nocode\_rt\_con} & \texttt{L8} ($\lambda=0.01$) & 0.9682 & 0.9473 & 1.0000 & 1.0000 & 0.9590 \\
\texttt{B\_nocode\_rt\_con} & \texttt{L12} ($\lambda=0.01$) & 0.9625 & 0.9380 & 1.0000 & 1.0000 & 0.9514 \\
\texttt{B\_nocode\_rt\_con} & \texttt{L15} ($\lambda=1$) & 0.9546 & 0.9251 & 1.0000 & 1.0000 & 0.9411 \\
\end{longtable}
}

\section{Implementation \& Hardware Reproducibility}
All three v1 workers ran on dedicated \texttt{us-south1-a} On-Demand \texttt{TPU~v5e} (\texttt{v5litepod-1}) nodes running Python~3.12, \texttt{jax[tpu]}, \texttt{rustc edition 2024}, and \texttt{stim}. The Rattle + unconfounded Rust ladder (Section~\ref{sec:rattle}) ran on a dedicated \texttt{us-west4-a} On-Demand \texttt{TPU~v5e} (\texttt{v5litepod-1}) node running Python~3.10, JAX~0.6.2, Flax~0.10.7, \texttt{rustc 1.100.1}, \texttt{stim 1.16.0}, and self-hosted Stage~3 \texttt{rattle} + \texttt{antt} built from \texttt{anthropics/rattle} \citep{anthropic2026rattle} ($6.89\,\mathrm{h}$ for Branches 1--3 plus $2.94\,\mathrm{h}$ for Branch~4, totaling $9.83\,\mathrm{h}$ TPU time; node deleted immediately after GCS backup). Prompt formatting uses \texttt{<|spec|>\textbackslash n\{spec\}\textbackslash n<|code|>\textbackslash n} for generation and \texttt{[SPEC]\{spec\}\allowbreak[ATTEMPT]\{buggy\}\allowbreak[VERIFIER]\{diag\}\allowbreak[FIX]} for repair SFT. The Rust runtime in \texttt{rust\_runtime/qlib.rs} enforces affine consumption via \texttt{pub struct Qubit(usize)} lacking \texttt{Copy} and \texttt{Clone}, exposing \texttt{new\_array::<N>()}, \texttt{new\_mapped::<N>(ids)}, \texttt{borrow\_peek(\&Qubit)}, \texttt{h}, \texttt{s}, \texttt{cx}, \texttt{cz}, \texttt{tick}, \texttt{mr}, \texttt{detector}, \texttt{observable}, and \texttt{finish(self)}.
\end{document}